\documentclass[preprint,12pt]{elsarticle}

\usepackage{amssymb}
\usepackage{amsmath}
\usepackage[section]{placeins}
\usepackage{lineno} 
\usepackage{url}
\usepackage{algorithm}
\usepackage{algpseudocode}
\usepackage{tabularx}

\usepackage{geometry}
\makeatletter
\newcommand{\StateWrap}[1]{%
  \State\parbox[t]{\dimexpr\linewidth-\ALG@thistlm\relax}{%
    \raggedright\strut #1\strut
  }%
}
\makeatother

\let\originalfootnoterule\footnoterule
\renewcommand{\footnoterule}{%
  \ifnum\value{page}>1\relax
    \originalfootnoterule
  \fi
}

\begin{document}

\begin{frontmatter}



\title{Coverage-aware and process-informed sequential learning for filament width prediction in extrusion bioprinting}

\author[wvu]{Ahmed Shoyeb Raihan}
\author[rit]{MD Ahasan Habib}
\author[sru]{Shah M. Limon}
\author[wvu]{Imtiaz Ahmed\corref{cor1}}
\ead{imtiaz.ahmed@mail.wvu.edu}

\cortext[cor1]{Corresponding author}

\affiliation[wvu]{
  organization={Department of Industrial and Management Systems Engineering,
                West Virginia University},
  city={Morgantown},
  postcode={26506},
  state={West Virginia},
  country={USA}
}

\affiliation[rit]{
  organization={Department of Mechanical and Mechatronics Engineering Technology,
                Rochester Institute of Technology},
  city={Rochester},
  postcode={14623},
  state={New York},
  country={USA}
}

\affiliation[sru]{
  organization={Department of Engineering, Slippery Rock University},
  city={Slippery Rock},
  postcode={16057},
  state={Pennsylvania},
  country={USA}
}

\begin{abstract}
Filament width governs pore architecture and geometric fidelity in extrusion-bioprinted scaffolds and depends jointly on extrusion pressure, print speed, nozzle diameter, standoff height, and hydrogel concentration. Because each experiment requires ink preparation, printing, and imaging, width models must be built from a few carefully chosen observations. Sequential machine learning, most often Bayesian optimization with a Gaussian process (GP) surrogate, meets this need by choosing each experiment from the data collected so far. However, its acquisition rules offer limited guidance for prediction: optimization criteria concentrate sampling near favorable responses, uncertainty sampling favors isolated settings, variance reduction can favor well-represented regions, and distance-based rules ignore predictive benefit. Standard GP kernels must also infer process interactions from sparse data. This study introduces the Adaptive Coverage-Aware Process-Informed Gaussian Process (ACAPI-GP). Its covariance supplements a Mat\'ern kernel with additive terms for material delivery, deposition geometry, and hydrogel composition, motivated by ink flow and mass conservation. Using distances induced by this covariance, the acquisition strategy first identifies the least-represented region of the design space and then selects, within that region, the setting expected to most reduce predictive variance. In a retrospective evaluation on 157 alginate--carboxymethyl cellulose measurements over 30 matched partitions, ACAPI-GP reduced mean root mean square error (RMSE) by 11.7\% relative to the strongest competing strategy. A factorial comparison showed a larger contribution from coverage-aware acquisition, with a further gain from the process-informed covariance. The selected observations also reduced RMSE for eleven benchmark regressors. ACAPI-GP can therefore guide experiment planning in bioprinting and other data-limited smart manufacturing processes.
\end{abstract}




\end{frontmatter}

\section{Introduction}
\label{sec:introduction}

Three-dimensional bioprinting allows tissue engineers to prescribe both the external shape of a construct and the arrangement of material within it, as demonstrated in anatomically shaped tissue constructs \cite{Kang2016} and thick tissues with perfusable channels \cite{Kolesky2016}. Extrusion bioprinting is particularly suited to designs that require the continuous placement of a viscous hydrogel along a prescribed path: a pneumatic or mechanical system dispenses the ink through a nozzle to form filaments, which are stacked in successive layers. In scaffold fabrication, the placement of these filaments defines the pore architecture, and reproducing that architecture requires control over the dimensions of each printed filament.

Filament width directly determines the space left between adjacent strands. At a fixed toolpath spacing, wider strands leave smaller openings and can merge when the material spreads sufficiently \cite{Ribeiro2018}, which is why width is assessed alongside filament continuity and layer stacking as a measure of geometric fidelity \cite{Gillispie2020}. Achieving a target width therefore requires accounting for several material and process effects. In pneumatic extrusion, pressure drives flow through the nozzle, while print speed determines how that flow is distributed along the path, so that a faster traverse deposits less material per unit length at a given flow rate \cite{HabibKhoda2022}. Nozzle diameter sets the outlet size and the resistance to flow, standoff height sets the clearance through which the strand is deposited, and hydrogel concentration governs both flow and shape retention \cite{Paxton2017}. These effects are not independent. In alginate--carboxymethyl cellulose hydrogels, the sensitivity of width to pressure and standoff height varies with formulation \cite{Habib2018}. In practice, a nozzle change made to satisfy a design constraint typically requires a compensating change in pressure or speed to preserve the intended pore size \cite{Limon2024Porosity}.

Tuning these inputs by trial and error consumes material and printing time, is difficult to reproduce across campaigns, and must often be repeated when the ink or scaffold design changes \cite{Zanderigo2023}. Factorial experiments provide a systematic alternative \cite{Quigley2024}, but their size grows rapidly with the number of levels per input. Machine learning (ML) offers a more economical route by predicting width at untested settings from experimental observations. Linear regression with interaction terms \cite{Limon2024Porosity}, random forests \cite{Tian2021}, and ridge regression \cite{Choi2026} have been used to relate filament dimensions to material and process inputs. In each case, however, the model is fitted after the data have been collected, so its accuracy depends on where those observations were placed.

A predictor of this kind is reliable only where its training observations cover the operating window. Because each observation requires ink preparation, printing, imaging, and measurement, only a limited number can be collected in a campaign, and deciding where to collect them becomes as important as deciding how many \cite{Sacks1989}. A replicate at a well-characterized setting adds little information about how width changes elsewhere, whereas a print at an unexplored combination of inputs can inform predictions over a large part of the window. This study addresses the following problem: \emph{given a small set of initial prints and a fixed budget of additional prints, which settings should be printed so that the resulting model predicts filament width accurately across the operating window?}

Sequential learning addresses this problem by replacing a fixed experimental plan with an iterative one, in which a model fitted to the observations collected so far selects the next setting to print \cite{Wu2019,Raihan2026CASMART}. Bayesian optimization (BO) is the most established form of this approach. It combines a surrogate model, most often a Gaussian process (GP) that provides both a prediction and its uncertainty, with an acquisition function that scores candidate settings and determines where to sample next \cite{Frazier2018BO,RasmussenWilliams2006}. The acquisition function therefore defines what each new observation is meant to achieve. Standard BO criteria such as expected improvement (EI) and the upper confidence bound (UCB) prioritize settings that could improve an optimization objective \cite{Jones1998,Srinivas2012}. When the goal is prediction across the operating window, maximum variance (MV) sampling prioritizes the setting with the greatest predictive uncertainty \cite{GramacyLee2009}. Integrated variance reduction (IVR) considers how observing a candidate could reduce uncertainty across reference settings \cite{Cohn1996}, while largest-cluster maximum-distance (LCMD) selection extends coverage by favoring distant candidates in underrepresented regions \cite{Holzmuller2023}. None of these rules directs sampling toward poorly covered regions while also identifying, within such a region, the observation that would most improve prediction.

The surrogate model presents a further limitation. In a GP, the kernel specifies how strongly the widths at two settings are expected to vary together, and consequently, how the information gained from one print is transferred to others. Standard choices, such as a Mat\'ern kernel with a separate length scale for each input, treat the process inputs as independent axes and rely on the data to reveal their interactions \cite{RasmussenWilliams2006}. When observations are few, these interactions are poorly resolved, and the resulting covariance can misdirect both prediction and the selection of subsequent experiments \cite{Bemporad2023}. Additive kernels provide a means of combining several sources of covariance \cite{Duvenaud2011}, and engineering knowledge can guide how those sources are constructed \cite{Raissi2017}. For filament width, the relationships that govern material delivery, deposition geometry, and hydrogel composition indicate which printing conditions should inform each other, but such knowledge has not been incorporated into the covariance that guides sequential experimentation. 

\begin{figure}[!ht]
  \centering
  \includegraphics[scale=0.9]{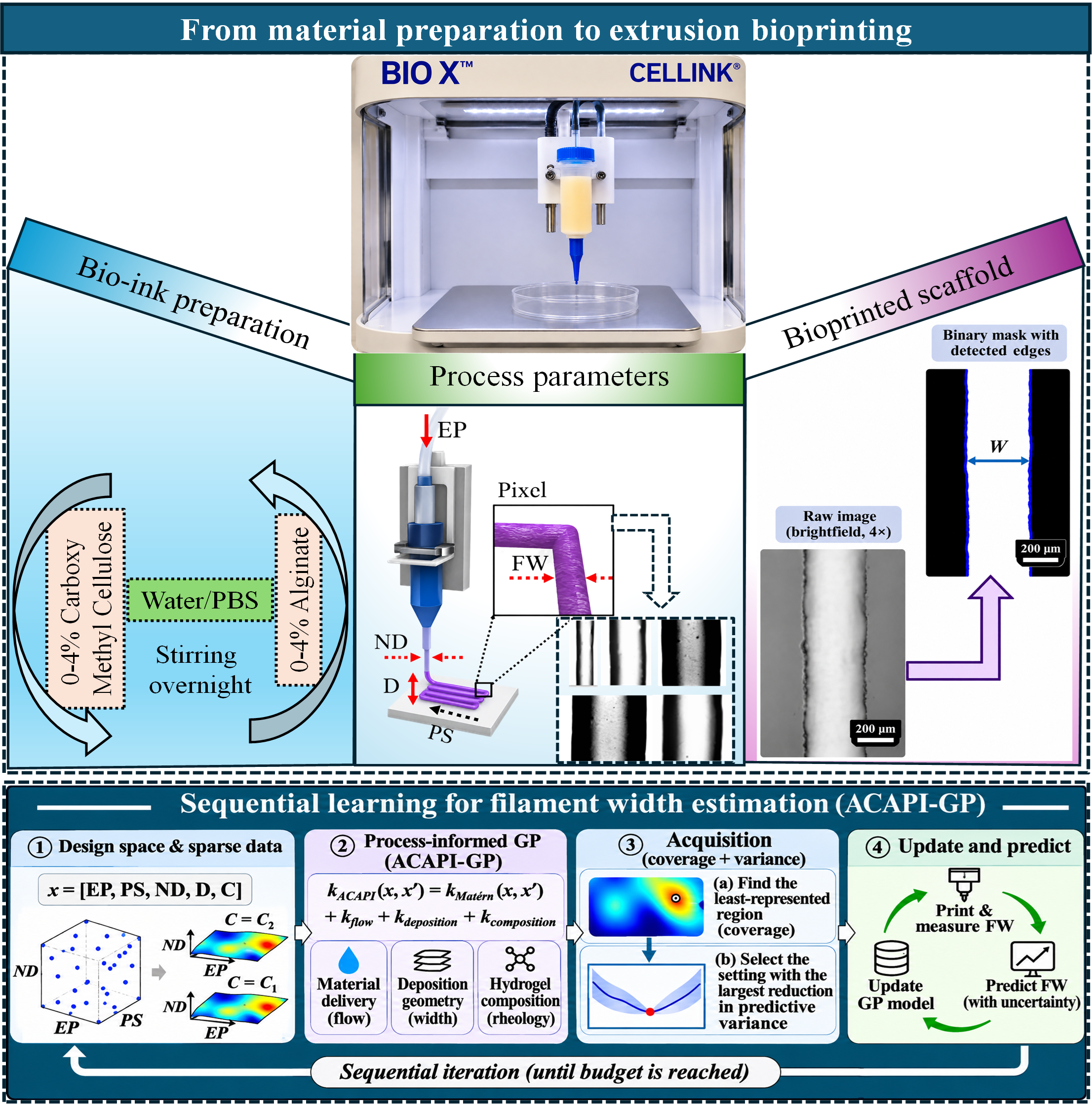}
\caption{Overview of the study. Top: hydrogel preparation, pneumatic extrusion, and filament width measurement (scale bars, \(200\,\mu\mathrm{m}\)). Bottom: the ACAPI-GP sequential learning loop; the kernel terms are weighted by adaptive amplitudes (Section~\ref{subsec:process-informed-gp}). EP, PS, ND, and FW denote extrusion pressure, print speed, nozzle diameter, and filament width (W in the binary mask), respectively; D and C denote nozzle standoff height and hydrogel concentration (ZH and WF in Table~\ref{tab:bioprinting-variables}). Panel elements are illustrative.}
  \label{fig:overview}
\end{figure}

This study introduces the Adaptive Coverage-Aware Process-Informed Gaussian Process (ACAPI-GP), which addresses both limitations through a single fitted covariance. The covariance supplements a Mat\'ern kernel with additive terms constructed from process descriptors. Power-law flow of a shear-thinning ink and mass conservation at deposition imply that the deposited cross-section depends multiplicatively on pressure, speed, and nozzle diameter \cite{HabibKhoda2022,Suntornnond2016}; these inputs therefore enter through their logarithms and are grouped into a material-delivery term (pressure and speed), a deposition-geometry term (nozzle diameter and the ratio of standoff height to diameter), and a composition term (hydrogel concentration). The amplitude of each term is re-estimated as observations accumulate. The acquisition strategy then proceeds in two stages. It first uses distances induced by the fitted covariance to identify the region of the candidate settings with the largest coverage deficit, and then selects, within that region, the setting expected to yield the greatest reduction in predictive variance across the operating window. Because both stages rely on the same covariance, the process descriptors shape where the next observation is collected as well as how it informs prediction. Figure~\ref{fig:overview} summarizes the experimental workflow and the sequential learning loop.

ACAPI-GP is evaluated on 157 filament width measurements from pneumatic extrusion of alginate--carboxymethyl cellulose hydrogels, spanning 91 combinations of the five process inputs. The evaluation is retrospective. In each of 30 randomized partitions, all methods begin from the same initial observations, draw additional observations from the same candidate pool, and are assessed on the same held-out measurements at matched budgets. ACAPI-GP is compared with six other sequential GP workflows and eleven regression models trained on randomly selected observations. A factorial component study separates the contributions of the covariance and the acquisition strategy, a transfer study examines whether the observations selected by ACAPI-GP benefit other model families, and budget sweeps characterize how performance depends on the numbers of initial and additional observations.

The main contributions of this work are as follows.
\begin{enumerate}
  \item A process-informed GP for filament width prediction, in which descriptors derived from ink flow and deposition geometry enter the covariance as additive terms whose weights adapt as observations accumulate.

  \item A two-stage acquisition strategy that first targets the least-represented region of the operating window and then selects the observation within it of greatest predictive value, with both stages defined by the same fitted covariance.

  \item A matched-budget evaluation on experimental bioprinting data that quantifies the separate contributions of the covariance and the acquisition strategy, demonstrates that the selected observations improve other regression models, and identifies the budget conditions under which the approach is advantageous.
\end{enumerate}

Although ACAPI-GP is demonstrated on extrusion bioprinting, neither of its components is specific to this process. The acquisition strategy requires only a fitted GP and a candidate pool, and the covariance requires only the relations through which process inputs act on the response, such as cure depth in light-based bioprinting or energy density in powder bed fusion. The framework therefore applies to other bioprinting modalities and manufacturing processes in which experiments are costly and data are limited.

The remainder of the paper is organized as follows. Section~\ref{sec:literature-review} reviews physical and data-driven models of filament width and GP-based sequential learning. Section~\ref{sec:bioprinting-data} describes the printing experiments and the dataset. Section~\ref{sec:research-methodology} presents the process-informed GP, the acquisition strategy, and the evaluation protocol. Section~\ref{sec:acapi-results-discussion} reports and discusses the results, and Section~\ref{sec:acapi-conclusion} concludes the paper.


\section{Literature Review}
\label{sec:literature-review}

This section reviews three areas of prior work: physical models of how filaments form, predictors trained on a fixed set of experiments, and sequential learning with Gaussian processes (GPs). It ends by stating what is missing and how ACAPI-GP addresses it.

\subsection{Physics-based prediction of filament width}
\label{subsec:filament-width-literature}

Physical models describe how extrusion and deposition determine the dimensions of a strand. For pneumatic extrusion of shear-thinning hydrogels, analytical models combine a power-law description of the ink with pressure-driven flow through the nozzle. The resulting flow rate grows as a power of both pressure and nozzle diameter \cite{Suntornnond2016,Tansell2026}. Conservation of mass then links the cross-section of the deposited strand to the flow rate divided by the print speed \cite{HabibKhoda2022}. Numerical models extend this description to line formation, spreading, and stabilization of the deposited scaffold \cite{Bonatti2021}. These models explain why pressure, speed, and nozzle size change the width, and they identify the quantities through which these effects act: the material delivered per unit length of path, and the nozzle height relative to the nozzle diameter.

Using these models for prediction requires flow properties and boundary conditions for the ink and printing regime of interest. The need for ink-specific characterization is evident in extrusion experiments in which shape fidelity responded more strongly to changes in pressure, print speed, and temperature for an alginate--cellulose blend than for a poly(ethylene glycol)-based hydrogel \cite{Borgia2026ShapeFidelity}. When a campaign records printing settings and filament widths but only partially characterizes the ink, the physical relations can still guide the structure of an empirical width model.

\subsection{Data-driven prediction with limited experimental data}
\label{subsec:experimental-design-literature}

Regression models have been used to predict filament dimensions directly from printing conditions. In pneumatic extrusion, regression with interaction terms has related width to process settings and hydrogel concentration \cite{Limon2024Porosity}. Linear and random forest models trained on data pooled from several studies improved diameter prediction relative to models built on a single study, although the pooled data came from different printing and reporting practices \cite{Tian2021}. In coaxial extrusion, ridge regression predicted width at intermediate concentrations and flow settings \cite{Choi2026}. In composite extrusion, a neural network gave smaller width errors than tree ensembles, with the small training set identified as a limiting factor \cite{Shi2023Filament}. When few data exist for a new ink, transfer learning can draw on data from related materials \cite{Bracco2025}. Across these studies, accuracy depends on which conditions appear in the training data, and the link between printing conditions and width can itself change with factors such as temperature \cite{Li2021}.

Some data-driven models use intermediate quantities to link printing conditions to deposited geometry. Fuzzy inference and hierarchical models have used this approach to predict line width, strand diameter, and print resolution \cite{Sedigh2022,Bone2020,Oh2023}. Oh et al. extended their rheology-informed approach to suspended bioprinting, where they combined printing settings with measured support-bath properties to predict resolution and vertical placement error \cite{Oh2025Suspended}. Other studies have used measured ink flow behavior or in-process flow readings to estimate deposited geometry \cite{Wang2026Embedded,Tseng2025Width}. These measurements require material tests or instrumentation during printing. Data-driven models have also been used to classify printability or predict an overall shape score \cite{Fu2021Printability,Walecki2026,AbuMaria2026}. The present study focuses on filament width and uses the recorded process settings and hydrogel concentration as inputs.

All of these workflows fit the model only after the training data have been collected. Studies of dimensional prediction show that accuracy changes with the number of training observations, and studies of materials datasets show that many similar records add little new information \cite{McGregor2022Dimensions,Li2023DataRedundancy}. Replicates are still useful for estimating variability \cite{Ye2025,Binois2019Replication}, but under a tight budget, one more width at a setting that is already well measured may contribute less than a first measurement at a rarely sampled setting. A standard regression fit gives every observation the same weight, regardless of the new information it provides, and a point prediction cannot show how one more observation would change predictions at other settings. The interpretation of the resulting errors also depends on which observations are held out and how the model is selected \cite{Vabalas2019,Roberts2017}, which is why this study compares all methods on the same held-out observations.

\subsection{Sequential learning and Gaussian process acquisition}
\label{subsec:sequential-acquisition-literature}

Sequential learning replaces a fixed dataset with an iterative procedure in which the current model chooses the next observation \cite{Wu2019}. In additive manufacturing, it has been used to predict melt pool geometry, classify melt pool defects, and detect part warping \cite{Raihan2024Geometry,Raihan2025Defects,Moon2025}. It has also guided the choice of tensile tests when a model of process and properties was moved to a new printer \cite{Zheng2025}. In each case, the acquisition rule determines what makes an observation useful. BO chooses observations to improve a specified objective. It has been used to study trade-offs in material extrusion, select thermoplastic printing settings, and reduce machining cost \cite{Myung2025,Sakai2026,Karandikar2026}. In hydrogel extrusion, the objectives have included finding printable formulations and improving shape fidelity \cite{Ruberu2021,OhPark2026BO}. Zhang and colleagues used a GP-based BO loop to search for ink compositions in silico, with filament width and other printability measures evaluated on generated scaffold images \cite{Zhang2026Deposition}. Standard BO criteria such as EI and UCB favor settings that appear promising for the chosen objective \cite{Jones1998,Srinivas2012,Kushner1964}. With a small budget, this focus can leave other parts of the operating window sparsely sampled.

For prediction, an observation should instead be judged by its contribution to the model. GPs are suited to this purpose because, in addition to a prediction and its variance, they provide a posterior covariance that quantifies how observing one setting would reduce uncertainty at others \cite{RasmussenWilliams2006, MehtaShao2021}. Pointwise uncertainty has been used to choose images for labeling in manufacturing and inputs for simulation \cite{VanHoutum2021,Mojumder2023}, and integrated prediction error has guided replication and exploration in stochastic kriging \cite{Ding2025}. Other work separates learning about model parameters from learning about predictions at the inputs of interest \cite{MacKay1992,KrauseSingh2008,BickfordSmith2023}. Two criteria are most relevant to the present problem. Maximum variance selects the setting where the GP is most uncertain \cite{GramacyLee2009}. When data are sparse, this is often an isolated setting at the edge of the operating window whose width provides little information about other settings. Integrated variance reduction addresses this by averaging the expected reduction in variance over a set of reference settings \cite{Cohn1996}. When those settings cluster in a few regions, as they often do in experimental data, the average can favor candidates that inform settings already well covered. The candidate with the largest average gain may then lie far from the region that most needs data.

Coverage criteria determine which part of the operating window requires attention. Clustering methods for regression have used coverage to pick a region before applying a second rule to choose a candidate \cite{Wu2019PoolBased}. Largest cluster maximum distance selection assigns each candidate to its nearest acquired observation, picks the cluster with the largest sum of squared distances, and selects the candidate farthest from that cluster's center \cite{Holzmuller2023}. This rule extends the design, but within the chosen region it does not account for how strongly each candidate's response is related to responses elsewhere. A closer candidate may be more informative for prediction. Coverage and predictive value are therefore addressed by different criteria, and no existing rule combines them by using coverage to select a region and predictive value to select the candidate within it.

The value of any GP rule also depends on how the GP relates printing conditions to one another. With few observations, the fitted covariance can be poorly estimated and can misdirect the selection of observations \cite{Bemporad2023}, and the way the inputs are represented determines which settings the model treats as similar \cite{Liu2024Structure}. Prior knowledge can enter a GP in several ways. A physical model can serve as the mean, which the data then correct \cite{KennedyOHagan2001,Morcos2024,Ziatdinov2022Physics}; known linear relations can be built into the covariance \cite{Jidling2017}; and additive kernels can combine several sources of covariance, each with its own weight \cite{Duvenaud2011,Raissi2017}. In sequential optimization, physical models and transformed process inputs have changed which settings the surrogate selects \cite{Oikonomou2023,Khatamsaz2023Physics}, and in extrusion printing, process knowledge has informed models of pressure requirements and scaffold properties \cite{Yin2026}. These ideas have been used mainly for optimization or for models fitted to fixed data. In sequential design for prediction, the first observations must both span the process space and support estimation of the kernel \cite{GuWangBerger2018,Hvarfner2025}, so a covariance that encodes known structure is most valuable when data are scarce.

\subsection{Research gap and positioning of ACAPI-GP}
\label{subsec:literature-research-gap}

In summary, physical scaling relations are seldom used to structure empirical width models, prediction rules weigh either coverage or predictive value but not both, and GPs that include process knowledge have been used mainly for optimization. ACAPI-GP brings these elements together for filament width prediction. Its covariance represents material delivery, deposition geometry, and composition through additive terms based on the scaling relations in Section~\ref{subsec:filament-width-literature}. Its acquisition rule adapts the largest cluster coverage criterion to choose a region and then applies integrated variance reduction within that region. Because one fitted covariance defines both the distances used for coverage and the posterior covariance used to rank candidates, process knowledge shapes where observations are collected and how they are used. Section~\ref{sec:acapi-results-discussion} quantifies the contribution of each part at matched observation budgets.

\section{Bioprinting Experiments and Dataset}
\label{sec:bioprinting-data}

We collected the extrusion bioprinting data at Keene State College (Keene, NH, USA) during 2022--2023. The 157 observations were first reported in a regression study of filament width \cite{Limon2024Porosity} and were later used to train a deep neural network \cite{Limon2026MSEC}. In this study, we use the recorded printing settings and filament widths to evaluate sequential learning retrospectively.

\subsection{Materials and printing setup}
\label{sec:bioprinting-setup}

The hydrogels were prepared from sodium alginate derived from brown algae and medium-viscosity carboxymethyl cellulose (CMC), both supplied by Sigma-Aldrich (St.~Louis, MO, USA). We blended the polymers in an aqueous medium, stirred the mixtures overnight, and autoclaved them at \(121\,^\circ\mathrm{C}\) for \(20\,\mathrm{min}\) \cite{Limon2024Porosity}. The formulations ranged from 5 to 8\% (w/v) in total polymer concentration. The 8\% formulation contained 4\% (w/v) alginate and 4\% (w/v) CMC.

We characterized the flow behavior using a rotational rheometer (ARES-LS2, TA Instruments, New Castle, DE, USA) with \(20\,\mathrm{mm}\) parallel plates and a \(1.0\,\mathrm{mm}\) gap. Measurements were taken at \(25\,^\circ\mathrm{C}\) over shear rates of \(1\)--\(100\,\mathrm{s}^{-1}\). Viscosity decreased with increasing shear rate for all formulations \cite{Limon2024Porosity}. This shear-thinning behavior motivates the process descriptors in Eq.~\eqref{eq:acapi-process-descriptors}, which are computed from the recorded printing inputs.

Printing was performed at approximately \(22\,^\circ\mathrm{C}\) using a BIO X pneumatic extrusion bioprinter (CELLINK, Boston, MA, USA) with an unheated printhead. Regulated air pressure drove the hydrogel from a disposable \(3\,\mathrm{mL}\) barrel through a tapered dosing nozzle \(12.7\,\mathrm{mm}\) long. The barrel and nozzle were supplied by EFD (Nordson, Westlake, OH, USA). The printer deposited the hydrogel into a Petri dish on the stationary print bed along grid paths generated by a Visual Basic script and converted to printer-readable instructions. The upper panel of Fig.~\ref{fig:overview} shows the preparation, printing, and imaging workflow.

\subsection{Filament width extraction}
\label{sec:filament-width-extraction}

We imaged the deposited filaments from above within one minute of printing using an Olympus CK bright-field microscope at \(4\times\) magnification. The images captured the filaments before post-print crosslinking. We used Otsu thresholding in the MATLAB Image Processing Toolbox to produce binary masks. The first and last filament pixels across each sampled cross-section defined the two edges, as illustrated in the upper right of Fig.~\ref{fig:overview}. We converted the distance between the edges to millimeters using the calibrated scale of \(0.0086\,\mathrm{mm/pixel}\) \cite{Quigley2024}. Each recorded observation is the mean of three width readings taken on separate filaments from the same print.

\subsection{Dataset composition and process-space coverage}
\label{sec:bioprinting-coverage}

Each observation pairs a filament width in millimeters with five inputs. Extrusion pressure is the applied pneumatic pressure, and print speed is the nozzle travel speed along the programmed path. Nozzle diameter denotes the opening of the nozzle, and standoff height is the vertical gap between the nozzle tip and the printing surface. Hydrogel concentration (WF) is the combined mass of alginate and CMC in grams per \(100\,\mathrm{mL}\) of formulation. Table~\ref{tab:bioprinting-variables} gives the recorded ranges and the number of distinct levels for each input.

\begin{table}[!ht]
  \centering
  \small
  \caption{Inputs and response for filament width prediction. The input level counts are the numbers of distinct recorded values for each variable. Response limits are rounded to three decimal places.}
  \label{tab:bioprinting-variables}
  \begin{tabular}{@{}lllrr@{}}
    \hline
    Variable & Code & Unit & Recorded range & Levels \\
    \hline
    Extrusion pressure       & EP & kPa        & \(34.45\)--\(241.15\) & 15 \\
    Print speed              & PS & mm/s       & \(4\)--\(20\)          & 9  \\
    Nozzle diameter          & ND & mm         & \(0.21\)--\(0.84\)     & 4  \\
    Nozzle standoff height   & ZH & mm         & \(0.30\)--\(1.40\)     & 9  \\
    Hydrogel concentration   & WF & \% (w/v)   & \(5\)--\(8\)           & 4  \\
    \hline
    Filament width (response)& FW & mm         & \(0.076\)--\(2.739\)   & --- \\
    \hline
  \end{tabular}
\end{table}

\begin{figure}[!ht]
  \centering
  \includegraphics[width=\linewidth]{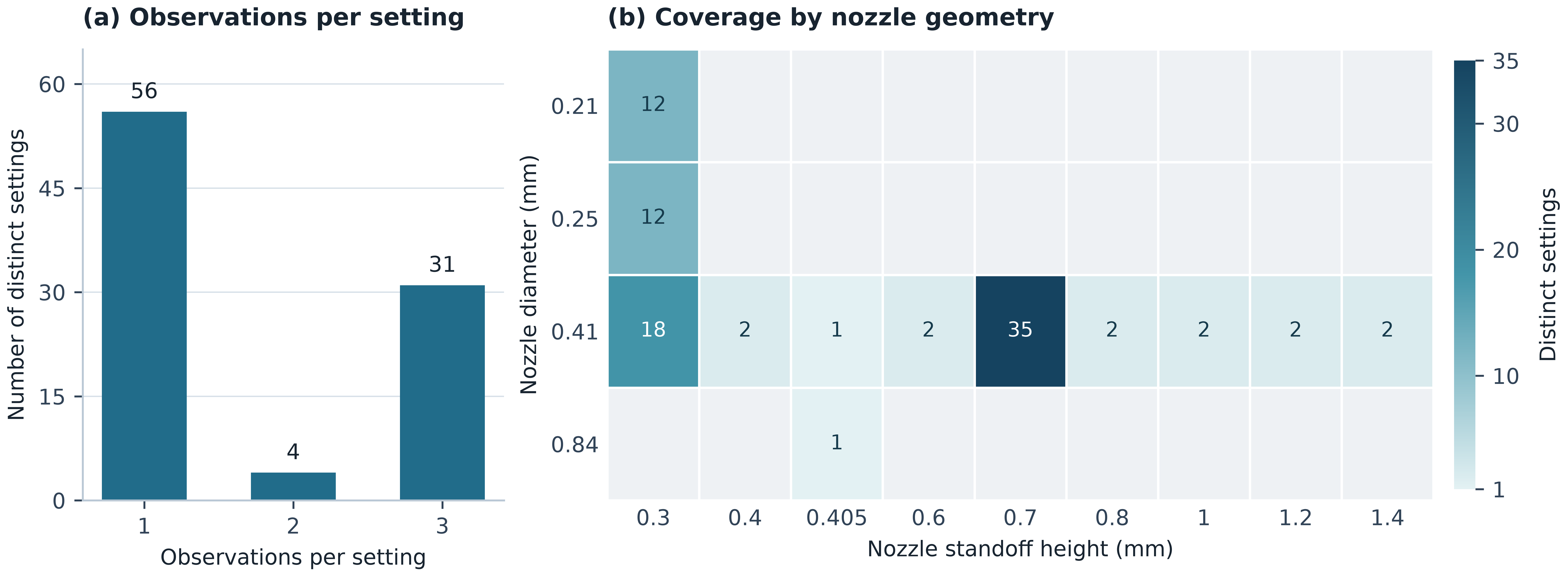}
  \caption{Coverage of the bioprinting dataset. (a) Number of distinct settings with one, two, or three recorded observations. (b) Number of distinct five-input settings at each combination of nozzle diameter and standoff height. Blank cells indicate combinations without recorded observations.}
  \label{fig:bioprinting-data-coverage}
\end{figure}

The 157 observations span 91 distinct combinations of the five inputs. Of these settings, 56 have one observation, four have two, and 31 have three (Fig.~\ref{fig:bioprinting-data-coverage}(a)). Repeated observations at the same setting came from separate prints made on the same day. Coverage was concentrated at a few input levels and combinations. For example, 124 of the 157 observations were recorded at a hydrogel concentration of 8\% (w/v). Of the 36 possible pairings of the four recorded nozzle diameters and nine standoff heights, 12 occur in the dataset (Fig.~\ref{fig:bioprinting-data-coverage}(b)). A nozzle diameter of \(0.41\,\mathrm{mm}\), paired with standoff heights of \(0.30\) or \(0.70\,\mathrm{mm}\), accounts for 53 of the 91 distinct settings. As a result, training sets with the same number of observations can cover different parts of the process space.

\section{Research Methodology}
\label{sec:research-methodology}

\subsection{Prediction problem and sequential learning formulation}
\label{subsec:sl-formulation}

The prediction task is to estimate the filament width at a printing
setting from a limited number of observations. For row \(i\), let
\(\mathbf{x}_i=(P_i,V_i,D_i,H_i,W_i)^\top\) denote extrusion
pressure, print speed, nozzle diameter, nozzle standoff height, and
hydrogel concentration, respectively. The response \(y_i\) is the
recorded filament width in millimetres. The input ranges and units are
given in Table~\ref{tab:bioprinting-variables}.

In the pool-based formulation, the available inputs are indexed by
\(\mathcal{I}_{\mathrm{dev}}\). Initially, widths have been revealed
only for the subset indexed by \(\mathcal{A}_0\). After \(t\)
sequential acquisitions, \(\mathcal{A}_t\) indexes the rows with
revealed widths and
\(\mathcal{U}_t=\mathcal{I}_{\mathrm{dev}}\setminus\mathcal{A}_t\)
indexes the remaining candidates. The learner selects a row
\(i_t^\star\in\mathcal{U}_t\), reveals its width \(y_{i_t^\star}\),
and adds \((\mathbf{x}_{i_t^\star},y_{i_t^\star})\) to the
training data. Each row can be selected once. Separate observations
at the same printing setting retain their own row indices.

Let \(n_0=|\mathcal{A}_0|\) be the initial design size and \(B\) the
sequential acquisition budget. The learning problem is to choose
the \(B\) additions so that the predictor fitted to the resulting
\(n_0+B\) observations estimates filament width accurately across
the process space.

\subsection{Gaussian process surrogate and acquisition functions}
\label{subsec:bo-benchmarks}

All sequential workflows in this study share two components. A surrogate model, here a GP, is fitted to the widths observed so far and provides a prediction and its uncertainty at every candidate setting. An acquisition function then converts these quantities into a score that determines which setting is observed next \cite{Frazier2018BO}. The same two components underlie BO, in which the acquisition function seeks the setting that optimizes an objective. In the present study, the goal is instead an accurate predictor across the operating window, and the workflows differ in what each new observation is meant to achieve. This section describes the GP surrogate shared by the benchmark workflows and the acquisition functions they use.

\subsubsection{Gaussian process surrogate}
\label{subsubsec:gp-surrogate}

A GP defines a distribution over functions whose values at any finite set of inputs are jointly Gaussian. Its mean function gives the expected response at each input, and its covariance function, also called a kernel, describes how responses at different inputs vary together \cite{RasmussenWilliams2006}. At iteration \(t\), the GP for the latent filament width function \(f\) and the corresponding observation model are
\begin{equation}
  f\sim\mathcal{GP}(m_t,k_t),
  \qquad
  \widetilde{y}_i=f(\mathbf{z}_i)+\varepsilon_i,
  \qquad
  \varepsilon_i\overset{\mathrm{iid}}{\sim}
  \mathcal{N}(0,\sigma_{n,t}^{2}).
  \label{eq:acapi-gp-model}
\end{equation}
Here, \(\mathbf{z}_i\) and \(\widetilde{y}_i\) denote the input vector and observed width on the standardized scale. The constant mean \(m_t\) is the average of the standardized widths acquired so far, and \(\sigma_{n,t}^{2}\) is the observation noise variance, assumed to be common across printing settings.

Let \(\widetilde{\mathbf{y}}_t\) contain the standardized widths of the \(n_t=n_0+t\) acquired rows. The signal covariance matrix for these rows is \(\mathbf{K}_t=[k_t(\mathbf{z}_i,\mathbf{z}_j)]_{i,j\in\mathcal{A}_t}\). The covariance matrix used for fitting is \(\mathbf{C}_t=\mathbf{K}_t+(\sigma_{n,t}^{2}+\epsilon)\mathbf{I}\), where \(\epsilon\) is a diagonal jitter term used to stabilize the factorization. For a prediction input \(\mathbf{z}\), let \(\mathbf{k}_t(\mathbf{z})\) be the column vector of signal covariances between \(\mathbf{z}\) and the acquired inputs. Conditioning on the acquired widths gives the posterior mean and covariance
\begin{align}
  \mu_t(\mathbf{z})
    &=m_t+\mathbf{k}_t(\mathbf{z})^\top\mathbf{C}_t^{-1}
      (\widetilde{\mathbf{y}}_t-m_t\mathbf{1}),
      \label{eq:acapi-post-mean}\\
  c_t(\mathbf{z},\mathbf{z}')
    &=k_t(\mathbf{z},\mathbf{z}')
      -\mathbf{k}_t(\mathbf{z})^\top\mathbf{C}_t^{-1}
       \mathbf{k}_t(\mathbf{z}').
      \label{eq:acapi-post-covariance}
\end{align}
The posterior mean provides the width estimate on the standardized scale. The diagonal \(\sigma_t^2(\mathbf{z})=c_t(\mathbf{z},\mathbf{z})\) gives the uncertainty in the latent width at that setting. The cross-covariance \(c_t(\mathbf{z},\mathbf{z}')\) links uncertainty at two settings and is used later to quantify how observing a width at one setting can reduce uncertainty at another.

The baseline GPs use a Mat\'ern \(5/2\) signal kernel with a separate length scale for each input \cite{RasmussenWilliams2006}. Suppressing iteration subscripts on the kernel parameters, the scaled distance and the resulting covariance are
\begin{align}
  r(\mathbf{z},\mathbf{z}')
    &=\left[\sum_{j=1}^{d}
      \frac{(z_j-z_j')^2}{\ell_j^2}\right]^{1/2},
      \label{eq:acapi-ard-distance}\\
  k_{\mathrm{M}}(\mathbf{z},\mathbf{z}')
    &=\sigma_f^2
      \left(1+\sqrt{5}\,r+\frac{5}{3}r^2\right)
      \exp(-\sqrt{5}\,r),
      \label{eq:acapi-matern}
\end{align}
where \(d\) is the number of inputs and \(\sigma_f^2\) is the signal variance. A shorter length scale \(\ell_j\) makes the covariance decay more rapidly as input \(j\) changes. At each iteration, the baseline GP estimates the signal variance, length scales, and observation noise variance by maximizing the marginal likelihood of the acquired widths.

For implementation, each input variable is centered and scaled using the development inputs. The widths are standardized as \(\widetilde{y}_i=(y_i-\bar{y}_0)/s_y\), where \(\bar{y}_0\) and \(s_y\) are the mean and population standard deviation of the initial widths, with a fallback scale for near-constant initial responses. Both transformations are fixed within a run. The acquisition functions use the GP posterior on this standardized scale, and the predicted width is converted back to millimetres as \(\widehat{y}_t(\mathbf{x})=\bar{y}_0+s_y\mu_t(\mathbf{z})\).

\subsubsection{Acquisition functions}
\label{subsubsec:benchmark-acquisition-functions}

The GP posterior supplies a mean prediction \(\mu_t(\mathbf{z})\) and a latent standard deviation \(\sigma_t(\mathbf{z})\) at each candidate input. Three of the benchmark acquisition functions score candidates from these two quantities. Two of them, EI and the UCB, were developed for optimization. They are included as reference criteria and are applied with filament width as the quantity to be maximized. Their results show how selection driven by an optimization target performs when the goal is prediction across the operating window, as would occur if a standard BO toolkit were used without modification. The third, MV, is a prediction-oriented criterion that selects by uncertainty alone.

Treating filament width as the quantity to be maximized, EI evaluates each candidate against an improvement threshold. The incumbent \(b_t=\max_{i\in\mathcal{A}_t}\mu_t(\mathbf{z}_i)\) is the largest posterior mean among the acquired inputs. An improvement margin \(\xi\), expressed in the original width units, raises the threshold to \(b_t+\xi/s_y\) on the standardized scale. The difference between the candidate's posterior mean and this threshold is
\begin{equation}
  \Delta_t(\mathbf{z})
    = \mu_t(\mathbf{z})-b_t-\frac{\xi}{s_y},
  \qquad
  u_t(\mathbf{z})
    = \frac{\Delta_t(\mathbf{z})}{\sigma_t(\mathbf{z})},
  \label{eq:acapi-bo-improvement}
\end{equation}
where \(u_t(\mathbf{z})\) applies for \(\sigma_t(\mathbf{z})>0\). EI scores the expected amount by which the latent response exceeds the threshold, counting zero improvement below it \cite{Jones1998}. Under the Gaussian posterior, the EI score is
\begin{equation}
  a_t^{\mathrm{EI}}(\mathbf{z})
    = \Delta_t(\mathbf{z})\,\Phi\bigl(u_t(\mathbf{z})\bigr)
      + \sigma_t(\mathbf{z})\,\phi\bigl(u_t(\mathbf{z})\bigr),
  \label{eq:acapi-ei}
\end{equation}
where \(\Phi\) and \(\phi\) are the standard normal cumulative distribution and density functions, respectively.

The UCB combines the posterior mean with an uncertainty bonus \cite{Srinivas2012},
\begin{equation}
  a_t^{\mathrm{UCB}}(\mathbf{z})
    = \mu_t(\mathbf{z})+\kappa\,\sigma_t(\mathbf{z}),
  \label{eq:acapi-ucb}
\end{equation}
where \(\kappa\) controls the weight given to uncertainty. This bonus allows an uncertain candidate to receive a high score even when its predicted mean is modest.

MV gives priority to settings where the underlying width is most uncertain \cite{GramacyLee2009}. Its score is the latent posterior variance at the candidate,
\begin{equation}
  a_t^{\mathrm{MV}}(\mathbf{z})=\sigma_t^2(\mathbf{z}).
  \label{eq:acapi-mv}
\end{equation}

EI, UCB, and MV score candidates using the posterior mean or variance at the candidate itself. For prediction across the process space, the value of an observation also depends on how much it can reduce uncertainty at other settings. ACAPI-GP estimates that reduction using the posterior cross-covariance in Eq.~\eqref{eq:acapi-post-covariance}, which is determined by the fitted process-informed kernel.

\subsection{Process-informed Gaussian process}
\label{subsec:process-informed-gp}

ACAPI-GP augments the Mat\'ern kernel in Eq.~\eqref{eq:acapi-matern} with separate covariance terms for material delivery, deposition geometry, and hydrogel composition. Extrusion pressure drives material through the nozzle, and print speed affects how much material is deposited per unit path length for a given delivery rate. Nozzle diameter characterizes the outlet, while the ratio \(H/D\) describes the clearance relative to the outlet size. Hydrogel concentration supplies a descriptor of the formulation, which influences flow and shape retention \cite{HabibKhoda2022,Limon2024Porosity}. The resulting process descriptors are
\begin{equation}
  \mathbf{h}(\mathbf{x})
  = \left(
       \log(P/P_{\mathrm{ref}}),\
       \log(V/V_{\mathrm{ref}}),\
       \log(D/D_{\mathrm{ref}}),\
       \log(H/D),\
       W
    \right)^\top ,
  \label{eq:acapi-process-descriptors}
\end{equation}
where \(P_{\mathrm{ref}}\), \(V_{\mathrm{ref}}\), and \(D_{\mathrm{ref}}\) are fixed positive reference quantities in the corresponding physical units. Let \(\bar{h}_j\) and \(s_{h,j}\) be the mean and population standard deviation of descriptor \(j\) over the development inputs. Its scaled value is
\begin{equation}
   q_j(\mathbf{x})
    =\frac{h_j(\mathbf{x})-\bar{h}_j}
           {\sqrt{d_h}\max(s_{h,j},\tau_h)}.
  \label{eq:acapi-process-scaling}
\end{equation}
Here, \(d_h\) is the number of descriptors and \(\tau_h\) is a numerical floor on their standard deviations. The scale factor \(\sqrt{d_h}\) is common to all descriptors. The transformations in Eqs.~\eqref{eq:acapi-process-descriptors} and~\eqref{eq:acapi-process-scaling} depend only on the inputs and stay fixed within a run.

The groups are \(\mathbf{q}_{\mathrm{del}}=(q_1,q_2)^\top\), \(\mathbf{q}_{\mathrm{geo}}=(q_3,q_4)^\top\), and \(\mathbf{q}_{\mathrm{comp}}=(q_5)\). Each group contributes a linear covariance in its transformed descriptors with a shared nonnegative amplitude. Using \(\mathbf{x}\) and \(\mathbf{x}'\) for the original inputs corresponding to \(\mathbf{z}\) and \(\mathbf{z}'\), the fitted signal kernel is
\begin{equation}
  k_t(\mathbf{z},\mathbf{z}')
    = k_{\mathrm{M},t}(\mathbf{z},\mathbf{z}')
     +\sum_{g\in\mathcal{G}} \lambda_{g,t}
          \mathbf{q}_{g}(\mathbf{x})^\top\mathbf{q}_{g}(\mathbf{x}'),
  \qquad
  \mathcal{G}=\{\mathrm{del},\mathrm{geo},\mathrm{comp}\}.
  \label{eq:acapi-process-kernel}
\end{equation}
This additive construction \cite{Duvenaud2011} allows each group to contribute to the covariance through its own amplitude. The Mat\'ern component retains a joint nonlinear dependence on the five original inputs.

Let \(\boldsymbol{\theta}\) collect the signal variance, length scales, observation noise variance, and three group amplitudes. With \(\mathbf{e}_t=\widetilde{\mathbf{y}}_t-m_t\mathbf{1}\), ACAPI-GP estimates these parameters by minimizing
\begin{equation}
  \begin{aligned}
   \mathcal{L}_t(\boldsymbol{\theta})
     ={}&\frac{1}{2}\mathbf{e}_t^\top\mathbf{C}_t^{-1}\mathbf{e}_t
       +\frac{1}{2}\log|\mathbf{C}_t|+\frac{n_t}{2}\log(2\pi)\\
       &+\frac{1}{2}\sum_{g\in\mathcal{G}}
         \left[\frac{\log\lambda_g-\mu_\lambda}{s_\lambda}\right]^2 .
  \end{aligned}
  \label{eq:acapi-penalized-fit}
\end{equation}
The first line is the negative log marginal likelihood. The second line applies a Gaussian penalty to the log amplitudes, with center \(\mu_\lambda\) and scale \(s_\lambda\). These two penalty parameters remain fixed throughout a run. After each acquisition, the constant mean and covariance parameters, including the group amplitudes, are re-estimated from the enlarged set of observed responses.

\subsection{Coverage-aware acquisition}
\label{subsec:coverage-aware-acquisition}

The acquisition rule first uses the fitted signal kernel to identify a poorly represented region of the candidate pool. It then uses the posterior covariance from that kernel to decide which candidate in the region offers the greatest expected reduction in predictive variance.

\subsubsection{Region selection by kernel distance}
\label{subsubsec:kernel-region-selection}

At iteration \(t\), the squared distance between standardized inputs is induced by the fitted signal kernel in Eq.~\eqref{eq:acapi-process-kernel},
\begin{equation}
  d_t^2(\mathbf{z},\mathbf{z}')
     = k_t(\mathbf{z},\mathbf{z})
       +k_t(\mathbf{z}',\mathbf{z}')
       -2k_t(\mathbf{z},\mathbf{z}').
  \label{eq:acapi-kernel-distance}
\end{equation}
Small negative values due to roundoff are clipped to zero. This distance reflects differences in both the original inputs and the process descriptors, with weights determined by the fitted kernel. Each remaining row is assigned to its nearest acquired row, following the partition used in largest-cluster maximum-distance selection \cite{Holzmuller2023}. For candidate \(i\in\mathcal{U}_t\), let \(j_t(i)\) be its assigned center. The cluster attached to acquired row \(j\), and its aggregate coverage deficit, are
\begin{align}
  j_t(i)
    &= \underset{j\in\mathcal{A}_t}{\arg\min}\;
       d_t^2(\mathbf{z}_i,\mathbf{z}_j), \notag\\
  \mathcal{C}_{t,j}
    &= \{i\in\mathcal{U}_t:j_t(i)=j\}, \notag\\
  S_{t,j}
    &= \sum_{i\in\mathcal{C}_{t,j}}
       d_t^2(\mathbf{z}_i,\mathbf{z}_j).
       \label{eq:acapi-coverage-deficit}
\end{align}
Summing squared distances gives greater priority to regions containing many candidates far from their center. The eligible subset \(\mathcal{E}_t\) consists of the candidates in the nonempty cluster with the greatest \(S_{t,j}\). If all nearest-center squared distances are at most a numerical tolerance \(\tau_d\), the variance-reduction criterion is applied to the full remaining pool, \(\mathcal{E}_t=\mathcal{U}_t\). Equal nearest distances are resolved by acquisition order, and numerically tied maximum scores are resolved by seeded draws.

\subsubsection{Candidate selection by predictive variance reduction}
\label{subsubsec:acapi-variance-reduction}

For a candidate \(i\in\mathcal{E}_t\), the potential value of observing its width depends on how strongly its latent response covaries with responses at the inputs of interest. With the current hyperparameters held fixed, Gaussian conditioning gives the reduction in latent posterior variance at a reference row \(r\) after observing the candidate,
\begin{equation}
  \Delta v_t(r;i)=
  \frac{c_t(\mathbf{z}_r,\mathbf{z}_i)^2}
       {\sigma_t^2(\mathbf{z}_i)+\sigma_{n,t}^2+\epsilon}.
  \label{eq:acapi-point-variance-reduction}
\end{equation}
The numerator is the squared posterior cross-covariance with reference row \(r\). The denominator accounts for the latent variance and observation noise at the candidate, with the same diagonal jitter used in the GP fit. Under the fixed-parameter Gaussian update, this variance reduction is independent of the as-yet unobserved width.

Following the integrated variance reduction principle \cite{Cohn1996,GramacyLee2009}, ACAPI-GP averages Eq.~\eqref{eq:acapi-point-variance-reduction} over all development rows and selects
\begin{equation}
  G_t(i)=\frac{1}{|\mathcal{I}_{\mathrm{dev}}|}
         \sum_{r\in\mathcal{I}_{\mathrm{dev}}}\Delta v_t(r;i),
  \qquad
  i_t^\star=\underset{i\in\mathcal{E}_t}{\arg\max}\;G_t(i).
  \label{eq:acapi-integrated-variance-reduction}
\end{equation}
The reference rows stay fixed within each run and include both acquired and remaining development inputs, with equal weight per row. Repeated settings therefore contribute once for each row in which they occur. The coverage step determines where to acquire the next observation. Within that region, \(G_t\) determines which width is expected to be most informative across the reference inputs.

\subsection{Sequential workflow}
\label{subsec:acapi-sequential-workflow}

\begin{figure}[!ht]
  \centering
  \includegraphics[width=\linewidth]{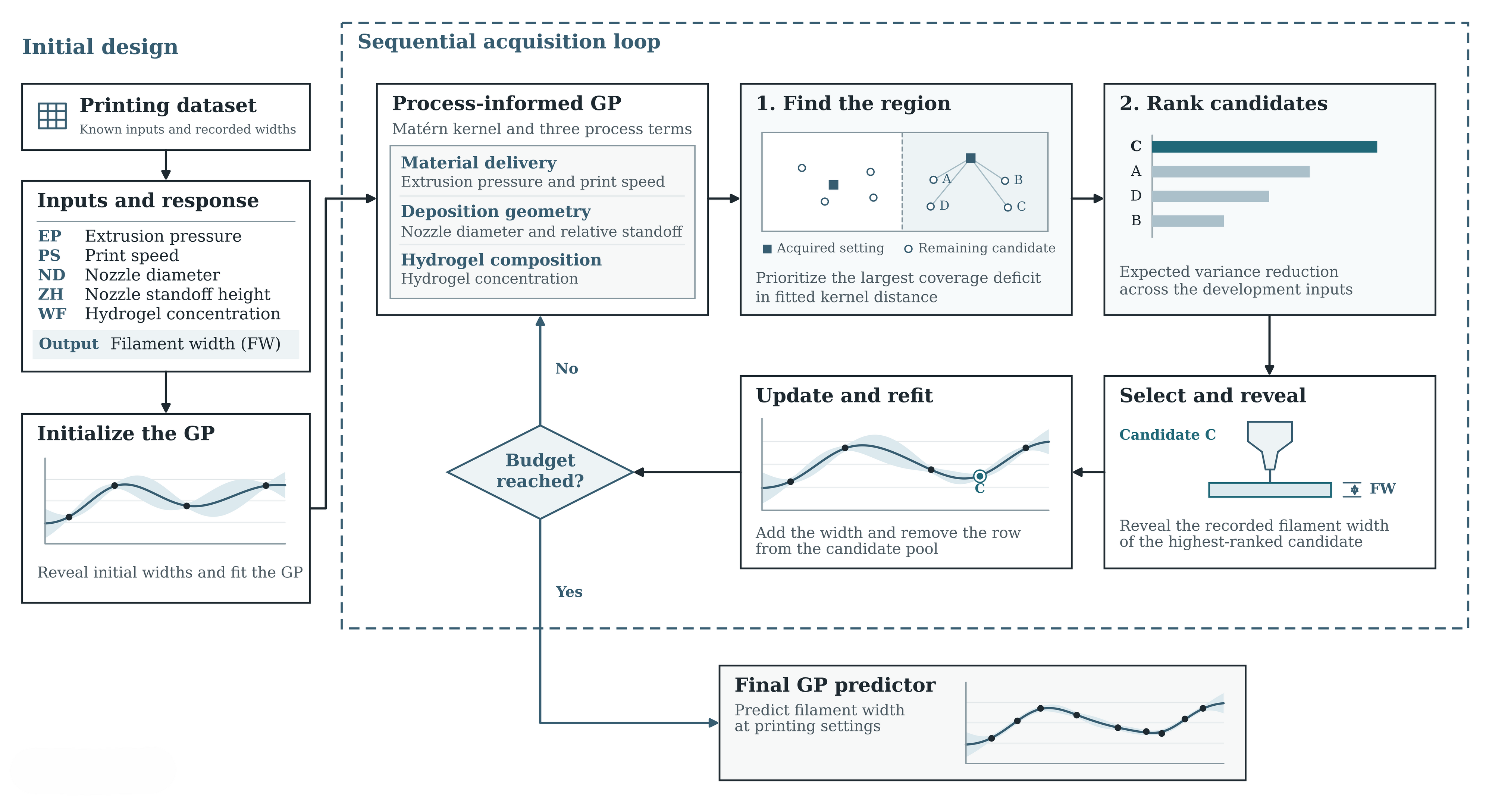}
  \caption{ACAPI-GP framework for filament width prediction.
  The dashed outline encloses the sequential acquisition loop.
  In the illustrated iteration, candidates A--D belong to the
  prioritized region, and candidate C is selected because it
  offers the largest expected reduction in predictive variance
  across the development inputs. The GP curves and uncertainty
  bands are schematic.}
  \label{fig:acapi-gp-framework}
\end{figure}

Figure~\ref{fig:acapi-gp-framework} details one iteration of the loop summarized in the lower panel of Fig.~\ref{fig:overview}, showing how ACAPI-GP uses a process-informed GP to guide sequential acquisition. The initial GP is fitted to the filament widths in the initial design, and the remaining development rows form the candidate pool. At each iteration, the fitted kernel defines the distances used to identify the region with the largest coverage deficit. Within that region, the posterior covariance of the same GP is used to rank candidates by their expected reduction in predictive variance across all development inputs.

Once the highest-ranked candidate has been selected, its recorded width is revealed and added to the training set. The candidate is removed from the pool, and the GP is refitted. The refit updates the width predictor, the kernel distances used to assess coverage, and the posterior covariance used to rank candidates in the next iteration. When the sequential budget is reached, the posterior mean of the final GP gives the filament width predictions in the original units. Algorithm~\ref{alg:acapi-gp} specifies the selection and refitting steps, including the condition under which the full remaining pool is eligible for ranking.

\begin{algorithm}[!ht]
\caption{ACAPI-GP for filament width prediction}
\label{alg:acapi-gp}
\small

\begin{tabularx}{\linewidth}{@{}l@{\enspace}>{\raggedright\arraybackslash}X@{}}
\textbf{Input} &
Development inputs \(\{\mathbf{x}_i\}_{i\in\mathcal{I}_{\mathrm{dev}}}\),
initial row indices \(\mathcal{A}_0\) and their widths,
a procedure for revealing the width of a selected row,
and sequential budget \(B\). \\
\textbf{Output} &
Final width predictor \(\widehat y_B\) and ordered acquisition
sequence \((i_0^\star,\ldots,i_{B-1}^\star)\).
\end{tabularx}

\begin{algorithmic}[1]
  \StateWrap{Standardize the inputs and process descriptors using the
    development inputs. Set the response transformation using the
    initial widths.}
  \StateWrap{Fit the process-informed GP to the initial observations
    using Eq.~\eqref{eq:acapi-penalized-fit}.}

  \For{\(t=0,\ldots,B-1\)}
    \StateWrap{Form the remaining pool
      \(\mathcal{U}_t=\mathcal{I}_{\mathrm{dev}}\setminus\mathcal{A}_t\).}
    \StateWrap{Compute kernel distances using
      Eq.~\eqref{eq:acapi-kernel-distance}. Assign each candidate
      \(i\) to its nearest acquired row \(j_t(i)\) and compute the
      coverage deficits using Eq.~\eqref{eq:acapi-coverage-deficit}.}

    \If{\(\displaystyle\max_{i\in\mathcal{U}_t}
      d_t^2(\mathbf{z}_i,\mathbf{z}_{j_t(i)})\leq\tau_d\)}
      \State Set \(\mathcal{E}_t\gets\mathcal{U}_t\).
    \Else
      \StateWrap{Set \(\mathcal{E}_t\) to the nonempty cluster with
        the largest coverage deficit \(S_{t,j}\).}
    \EndIf

    \StateWrap{For each \(i\in\mathcal{E}_t\), compute the expected
      reduction in predictive variance \(G_t(i)\), averaged over
      the development inputs, using
      Eq.~\eqref{eq:acapi-integrated-variance-reduction}.}
    \StateWrap{Select
      \(i_t^\star\in\arg\max_{i\in\mathcal{E}_t}G_t(i)\)
      and reveal its width \(y_{i_t^\star}\).}
    \StateWrap{Set
      \(\mathcal{A}_{t+1}\gets\mathcal{A}_t\cup\{i_t^\star\}\)
      and refit the GP using the updated observations.}
  \EndFor

  \StateWrap{\Return \(\widehat y_B\) in the original width units
    and the ordered acquisition sequence.}
\end{algorithmic}
\end{algorithm}

\subsection{Experimental setup and benchmark design}
\label{subsec:acapi-experimental-setup}

\subsubsection{Matched splits and observation budgets}
\label{subsubsec:acapi-benchmark-splits}

The main benchmark uses 30 runs with independently randomized row-wise splits of the same dataset. Each split contains 118 development rows and 39 held-out test rows. Within a run, all methods share these partitions and the same \(n_0=15\) initial rows drawn at random from the development set. With \(B=50\) additional rows, each final predictor is fitted to 65 observations. Test inputs and widths are used only for evaluation. Because splitting is by row, observations recorded at the same printing setting can occur in both partitions. The benchmark thus measures prediction on held-out observations within the represented process space.

\subsubsection{Comparator fitting}
\label{subsubsec:acapi-comparator-fitting}

ACAPI-GP is compared with six other sequential GP workflows at the same observation budget. EI-BO and UCB-BO use filament width as the objective to maximize, and MV selects by latent predictive variance. IVR ranks the full remaining pool by the expected reduction in latent predictive variance, averaged with equal weight over the development rows. LCMD uses distances from the fitted baseline Mat\'ern signal kernel to identify the cluster with the largest sum of squared distances to its center and select the farthest candidate within it. Random GP draws rows uniformly without replacement. The six comparators use the same baseline GP specification and initialization protocol. Each workflow refits its GP after every addition, and all seven workflows are evaluated on the same held-out observations within each run.

The fixed-subset regressors comprise linear regression, ridge, lasso, a decision tree, Extra Trees, random forest, gradient boosting, XGBoost, support vector regression with a radial basis function kernel (RBF-SVR), a multilayer perceptron (MLP), and a deep neural network (DNN). The MLP and DNN are feedforward networks that differ in their training procedures and search grids. All eleven regressors use the same training rows as Random GP, including the shared initial observations and the random additions.

For regressors with tunable hyperparameters, the candidate configurations in Table~\ref{tab:acapi-regressor-hyperparameters} are evaluated separately in each run by three-fold grouped cross-validation within the selected training subset. Observations recorded at the same printing setting are assigned to the same fold. Input and response standardization are fitted on the training portion of each fold, and validation errors are calculated on the original filament width scale. The configuration with the lowest mean validation squared error across the folds is used to refit the regressor on the full selected training subset. The standardization statistics are re-estimated on that subset before held-out evaluation.

\subsubsection{Numerical and fitting settings}
\label{subsubsec:acapi-numerical-settings}

Table~\ref{tab:acapi-numerical-settings} gives the fitting and acquisition settings for the sequential GP workflows. Both GP specifications use bounded L-BFGS-B optimization in log-parameter space, with one seeded restart in addition to the default initial point. The main benchmark uses a master seed of 42 to derive the run and stage seeds. The reference quantities in Eq.~\eqref{eq:acapi-process-descriptors} are one unit of pressure, speed, and diameter, respectively, in the units of Table~\ref{tab:bioprinting-variables}.

\begin{table}[!ht]
\centering
\small
\caption{Numerical settings for the GP models and acquisition rules.
Variance and length-scale bounds refer to the standardized GP.}
\label{tab:acapi-numerical-settings}
\begin{tabular}{@{}p{0.36\linewidth}p{0.60\linewidth}@{}}
\hline
Setting & Value or rule \\
\hline
Mat\'ern signal variance \(\sigma_f^2\)
  & \([10^{-3},10^3]\) \\
Input length scales \(\ell_j\)
  & \([10^{-2},10^2]\) \\
Observation noise variance \(\sigma_{n,t}^2\)
  & \([10^{-6},10]\) \\
Diagonal jitter \(\epsilon\)
  & \(10^{-8}\) \\
Process amplitude \(\lambda_g\)
  & \([10^{-4},2]\), initialized at \(0.1\) at the default start \\
Log-amplitude penalty
  & \(\mu_\lambda=\log(0.1)\) and \(s_\lambda=1.25\) \\
Standardization safeguards
  & Set \(s_y=1\) if the initial width standard deviation is
    below \(10^{-12}\). Use \(\tau_h=10^{-12}\) for the descriptor
    scales. \\
EI improvement margin
  & \(\xi=0.01\,\mathrm{mm}\) in recorded width units \\
UCB uncertainty weight
  & \(\kappa=2\) \\
EI numerical evaluation
  & Floor the standard deviation at \(10^{-8}\). \\
Coverage fallback
  & Use \(\tau_d=10^{-14}\) for the nearest-center squared distances. \\
\hline
\end{tabular}
\end{table}

Table~\ref{tab:acapi-regressor-hyperparameters} lists the fixed estimator settings and the candidate values explored for each regressor. Stochastic regressors use seeds derived from the run and model identifiers. The software used in the experiments included Python 3.9.13, NumPy 1.26.3, SciPy 1.11.4, scikit-learn 1.6.1, and XGBoost 2.1.4. Estimator hyperparameters omitted from the table use the corresponding library defaults.

\begin{table}[!ht]
\centering
\footnotesize
\setlength{\tabcolsep}{4pt}
\renewcommand{\arraystretch}{1.12}
\caption{Fixed settings and hyperparameter search grids for the
fixed-subset regressors.}
\label{tab:acapi-regressor-hyperparameters}
\begin{tabular}{@{}p{0.17\linewidth}p{0.34\linewidth}p{0.43\linewidth}@{}}
\hline
Regressor & Fixed settings & Candidate values \\
\hline
Linear Regression
  & Ordinary least squares
  & No hyperparameter search \\

Ridge
  & Default estimator settings
  & Penalty \(\alpha\in\{0.1,1,10,100\}\) \\

Lasso
  & Maximum 20{,}000 iterations, tolerance \(10^{-6}\)
  & Penalty \(\alpha\in\{10^{-4},10^{-3},10^{-2},0.1,1\}\) \\

Decision Tree
  & Default settings for untuned parameters
  & Maximum depth of 2, 4, or unrestricted.
    Minimum leaf size of 1 or 3 \\

Extra Trees
  & 300 trees
  & Candidate feature fraction of 0.7 or 1.0.
    Minimum leaf size of 1 or 2 \\

Random Forest
  & 300 trees
  & Candidate feature fraction of 0.7 or 1.0.
    Minimum leaf size of 1 or 2 \\

Gradient Boosting
  & Learning rate of 0.05 and squared-error loss
  & 100 or 300 trees. Maximum depth of 1 or 2.
    Minimum leaf size of 1 or 3 \\

XGBoost
  & 300 trees, learning rate of 0.05, histogram-based tree
    construction, and squared-error objective
  & Maximum depth of 2 or 3. \(L_2\) regularization
    coefficient of 1 or 10 \\

RBF-SVR
  & Radial basis function kernel
  & \(C\in\{1,10,100\}\).
    \(\epsilon\in\{0.05,0.10\}\) on the standardized response scale \\

MLP
  & L-BFGS solver, maximum 1{,}500 iterations
  & Hidden layers \((32,16)\) or \((64,32,16)\).
    \(L_2\) penalty \(\alpha\in\{0.01,0.10\}\) \\

DNN
  & Hidden layers \((64,32,16)\), rectified linear activation,
    Adam solver, automatic batch size, and maximum 2{,}000
    iterations. Tolerance \(10^{-5}\), 50 iterations allowed
    without sufficient improvement, and validation-based
    early stopping disabled
  & \(L_2\) penalty \(\alpha\in\{0.001,0.01\}\).
    Initial learning rate of 0.001 or 0.003 \\
\hline
\end{tabular}
\end{table}

\subsection{Prediction metrics and paired comparisons}
\label{subsec:acapi-prediction-metrics}

For a given run and method, let \(\mathcal{I}_{\mathrm{test}}\) index the held-out rows, \(N_{\mathrm{test}}\) be their count, and \(e_i=\widehat{y}_i-y_i\) be the error in millimeters. The comparison uses RMSE, MAE, and \(R^2\),
\begin{align}
  \mathrm{RMSE}
    &=\left(\frac{1}{N_{\mathrm{test}}}
      \sum_{i\in\mathcal{I}_{\mathrm{test}}}e_i^2\right)^{1/2},
      \label{eq:acapi-rmse}\\
  \mathrm{MAE}
    &=\frac{1}{N_{\mathrm{test}}}
      \sum_{i\in\mathcal{I}_{\mathrm{test}}}|e_i|,
      \label{eq:acapi-mae}\\
  R^2
    &=1-\frac{\sum_{i\in\mathcal{I}_{\mathrm{test}}}e_i^2}
      {\sum_{i\in\mathcal{I}_{\mathrm{test}}}(y_i-\bar y_{\mathrm{test}})^2},
      \label{eq:acapi-r2}
\end{align}
where \(\bar y_{\mathrm{test}}\) is the mean recorded width of the test rows in that run. RMSE gives greater weight to large errors, MAE expresses the average absolute deviation, and \(R^2\) compares squared error against the variation in the held-out widths.

The metrics are computed within each run and summarized by their across-run mean and standard deviation, with the median also reported for the main benchmark. Paired comparisons use the same held-out rows. A paired gain is the comparator's error minus ACAPI-GP's error for RMSE and MAE, and ACAPI-GP's \(R^2\) minus the comparator's \(R^2\). Positive values therefore indicate an advantage for ACAPI-GP. Where reported, the 95\% percentile intervals for the mean gain are based on 2{,}000 resamples of paired run-level differences. These intervals describe variation across repeated, overlapping splits of the dataset.
\section{Results and Discussion}
\label{sec:acapi-results-discussion}

The evaluation first compares filament width prediction at a matched observation budget, then examines the contributions of the process-informed GP and the coverage-aware acquisition rule. A transfer study tests whether the observations selected by ACAPI-GP also improve other regressors. The subsequent analyses examine where prediction improves in the printing process, how accuracy changes with the observation budget, and how the computational cost compares with the time required to obtain an observation.

\subsection{Predictive accuracy at a matched observation budget}
\label{subsec:acapi-results-matched-budget}

All methods were evaluated after training on 65 observations under the matched protocol in Section~\ref{subsec:acapi-experimental-setup}. Within each run, the sequential workflows added 50 observations to a shared initial set of 15, and the fixed-subset regressors used the same random additions as Random GP.

Table~\ref{tab:acapi-results-matched-budget} shows that ACAPI-GP achieved the lowest mean RMSE and MAE and the highest mean \(R^2\) among the 18 methods. Its mean RMSE of \(0.188\,\mathrm{mm}\) was 11.7\% lower than that of IVR, the strongest sequential comparator by mean RMSE, and 11.9\% lower than that of LCMD. The reduction relative to XGBoost, the strongest fixed-subset regressor by mean RMSE, was 35.0\%. These reductions were calculated before rounding. Compared with IVR, ACAPI-GP also reduced mean MAE from \(0.143\) to \(0.128\,\mathrm{mm}\) and increased mean \(R^2\) from \(0.761\) to \(0.807\).

\begin{table}[!ht]
  \centering
  \footnotesize
  \setlength{\tabcolsep}{4pt}
  \renewcommand{\arraystretch}{1.12}
  \caption{Held-out filament width prediction at a training budget of
  65 observations. Values are the mean \(\pm\) standard deviation,
  with the median in parentheses, across 30 matched runs. Methods
  within each group are ordered by mean RMSE before rounding.}
  \label{tab:acapi-results-matched-budget}
  \begin{tabular}{@{}lrrr@{}}
    \hline
    Method & RMSE (mm) & MAE (mm) & \(R^2\) \\
    \hline
    \multicolumn{4}{@{}l}{\emph{Sequential GP workflows}} \\
    \textbf{ACAPI-GP} & \(0.188\pm0.073\;(0.173)\) & \(0.128\pm0.031\;(0.125)\) & \(0.807\pm0.185\;(0.851)\) \\
    IVR & \(0.213\pm0.062\;(0.208)\) & \(0.143\pm0.026\;(0.140)\) & \(0.761\pm0.157\;(0.797)\) \\
    LCMD & \(0.213\pm0.066\;(0.201)\) & \(0.143\pm0.029\;(0.136)\) & \(0.758\pm0.175\;(0.805)\) \\
    MV & \(0.213\pm0.064\;(0.205)\) & \(0.143\pm0.026\;(0.140)\) & \(0.757\pm0.165\;(0.798)\) \\
    EI-BO & \(0.239\pm0.088\;(0.209)\) & \(0.152\pm0.032\;(0.144)\) & \(0.693\pm0.213\;(0.778)\) \\
    UCB-BO & \(0.276\pm0.102\;(0.235)\) & \(0.164\pm0.038\;(0.158)\) & \(0.608\pm0.228\;(0.700)\) \\
    Random GP & \(0.291\pm0.103\;(0.266)\) & \(0.175\pm0.039\;(0.162)\) & \(0.540\pm0.352\;(0.613)\) \\
    \hline
    \multicolumn{4}{@{}l}{\emph{Fixed-subset regressors}} \\
    XGBoost & \(0.289\pm0.062\;(0.280)\) & \(0.196\pm0.032\;(0.198)\) & \(0.581\pm0.125\;(0.582)\) \\
    Random Forest & \(0.304\pm0.086\;(0.277)\) & \(0.199\pm0.040\;(0.192)\) & \(0.531\pm0.198\;(0.543)\) \\
    Gradient Boosting & \(0.312\pm0.075\;(0.301)\) & \(0.222\pm0.043\;(0.213)\) & \(0.507\pm0.172\;(0.526)\) \\
    RBF-SVR & \(0.314\pm0.089\;(0.316)\) & \(0.194\pm0.038\;(0.190)\) & \(0.508\pm0.193\;(0.477)\) \\
    Extra Trees & \(0.326\pm0.090\;(0.326)\) & \(0.202\pm0.044\;(0.196)\) & \(0.460\pm0.230\;(0.479)\) \\
    MLP & \(0.348\pm0.127\;(0.329)\) & \(0.202\pm0.053\;(0.204)\) & \(0.360\pm0.414\;(0.409)\) \\
    Decision Tree & \(0.356\pm0.096\;(0.358)\) & \(0.244\pm0.052\;(0.244)\) & \(0.340\pm0.304\;(0.353)\) \\
    DNN & \(0.369\pm0.118\;(0.364)\) & \(0.213\pm0.053\;(0.213)\) & \(0.277\pm0.446\;(0.374)\) \\
    Linear Regression & \(0.387\pm0.104\;(0.381)\) & \(0.255\pm0.052\;(0.265)\) & \(0.205\pm0.453\;(0.283)\) \\
    Ridge & \(0.393\pm0.097\;(0.382)\) & \(0.271\pm0.056\;(0.272)\) & \(0.196\pm0.398\;(0.247)\) \\
    Lasso & \(0.402\pm0.101\;(0.390)\) & \(0.279\pm0.062\;(0.285)\) & \(0.149\pm0.419\;(0.269)\) \\
    \hline
  \end{tabular}
\end{table}

\begin{figure}[!ht]
  \centering
  \includegraphics[width=\linewidth]{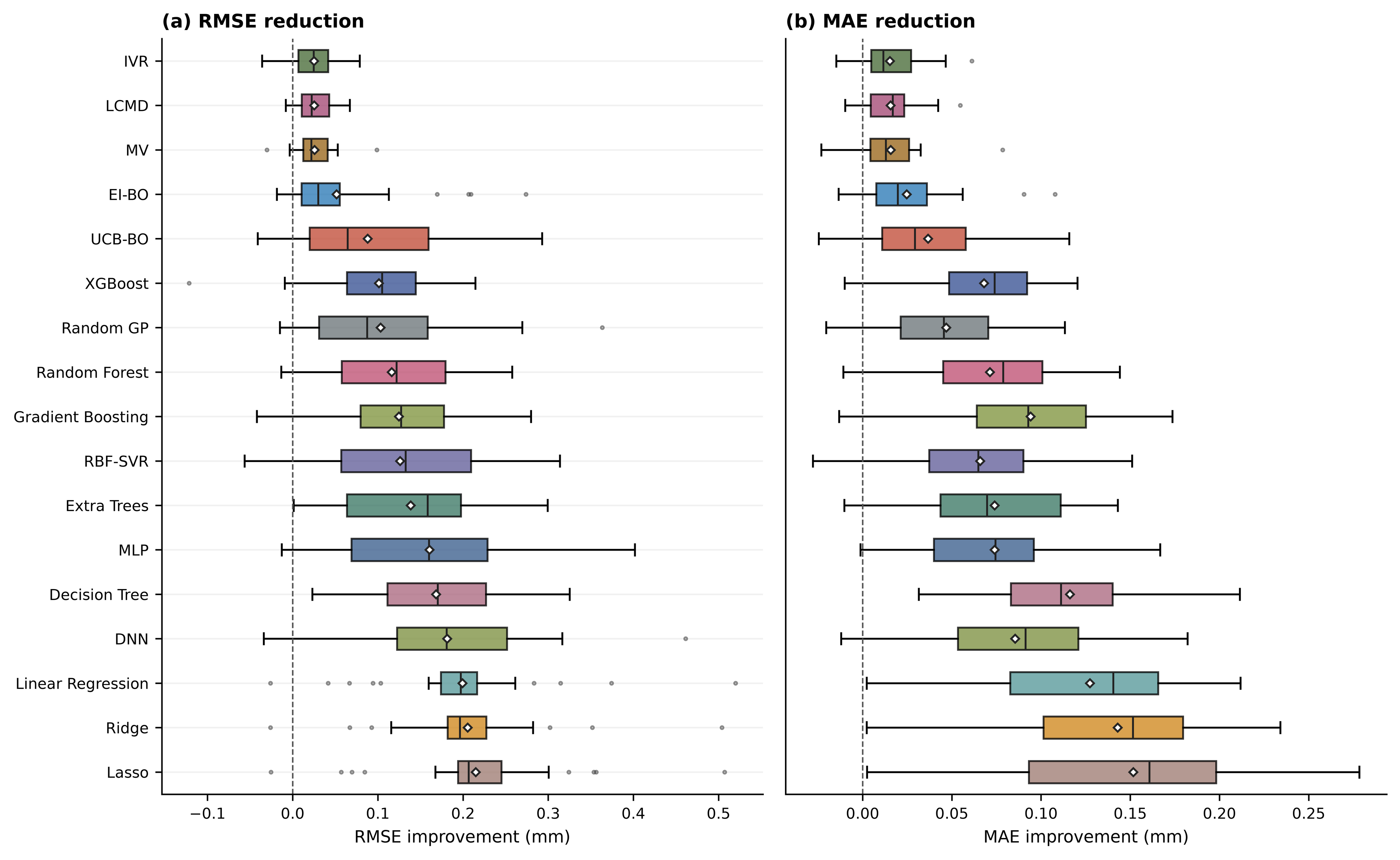}
  \caption{Paired reductions in held-out prediction error at a
  training budget of 65 observations. Panels (a) and (b) show
  differences in RMSE and MAE, respectively, calculated as the
  comparator's error minus ACAPI-GP's error on the same held-out
  observations in each of 30 matched runs. The dashed line marks
  zero difference, with positive values favoring ACAPI-GP. Boxes
  span the interquartile range, lines within the boxes mark medians,
  diamonds mark means, and dots beyond the whiskers show individual
  runs.}
  \label{fig:acapi-results-matched-rmse}
\end{figure}

Figure~\ref{fig:acapi-results-matched-rmse} shows the paired reductions in RMSE and MAE at the 65-observation budget. For every comparator, the interquartile ranges for both metrics lay entirely above zero, indicating that the central half of the run-level differences favored ACAPI-GP. Some individual runs favored the comparator. ACAPI-GP achieved lower RMSE in 27 of 30 matched runs against each of IVR and LCMD, and in 28 of 30 runs against each of MV and XGBoost.

\subsection{Contributions of the process-informed GP and the acquisition rule}
\label{subsec:acapi-results-component-study}

To separate the contributions of the covariance and the acquisition rule, we crossed the baseline Mat\'ern GP and the process-informed GP with random selection and coverage-aware acquisition, using the same initial observations, held-out rows, and budget as the main benchmark. Under random selection, both GPs were fitted to identical observations, which isolates the effect of the covariance on a common training set. Under coverage-aware acquisition, each GP supplied its own kernel distances and posterior covariance, so the acquisition sequences could differ between the two formulations.

\begin{table}[!ht]
  \centering
  \small
  \setlength{\tabcolsep}{4pt}
  \renewcommand{\arraystretch}{1.12}
  \caption{Component study crossing two GP formulations with two acquisition rules. Values are the mean \(\pm\) standard deviation across 30 matched runs at 65 training observations.}
  \label{tab:acapi-results-components}
  \begin{tabular}{@{}llrrr@{}}
    \hline
    GP formulation & Selection & RMSE (mm) & MAE (mm) & \(R^2\) \\
    \hline
    Baseline Mat\'ern & Random & \(0.291\pm0.103\) & \(0.175\pm0.039\) & \(0.540\pm0.352\) \\
    Process-informed & Random & \(0.259\pm0.105\) & \(0.157\pm0.039\) & \(0.638\pm0.250\) \\
    Baseline Mat\'ern & Coverage-aware & \(0.216\pm0.068\) & \(0.146\pm0.028\) & \(0.751\pm0.180\) \\
    Process-informed & Coverage-aware & \(0.188\pm0.073\) & \(0.128\pm0.031\) & \(0.807\pm0.185\) \\
    \hline
  \end{tabular}
\end{table}

Coverage-aware acquisition produced the larger reduction in mean RMSE under both GP formulations (Table~\ref{tab:acapi-results-components}), with an average selection benefit of \(0.073\,\mathrm{mm}\). The process-informed covariance reduced mean RMSE by \(0.031\,\mathrm{mm}\) on identical random subsets and by \(0.028\,\mathrm{mm}\) under coverage-aware acquisition, giving an average benefit of \(0.030\,\mathrm{mm}\). Both changes also improved mean MAE and mean \(R^2\) at either level of the other component.

\begin{figure}[!ht]
  \centering
  \includegraphics[width=\linewidth]{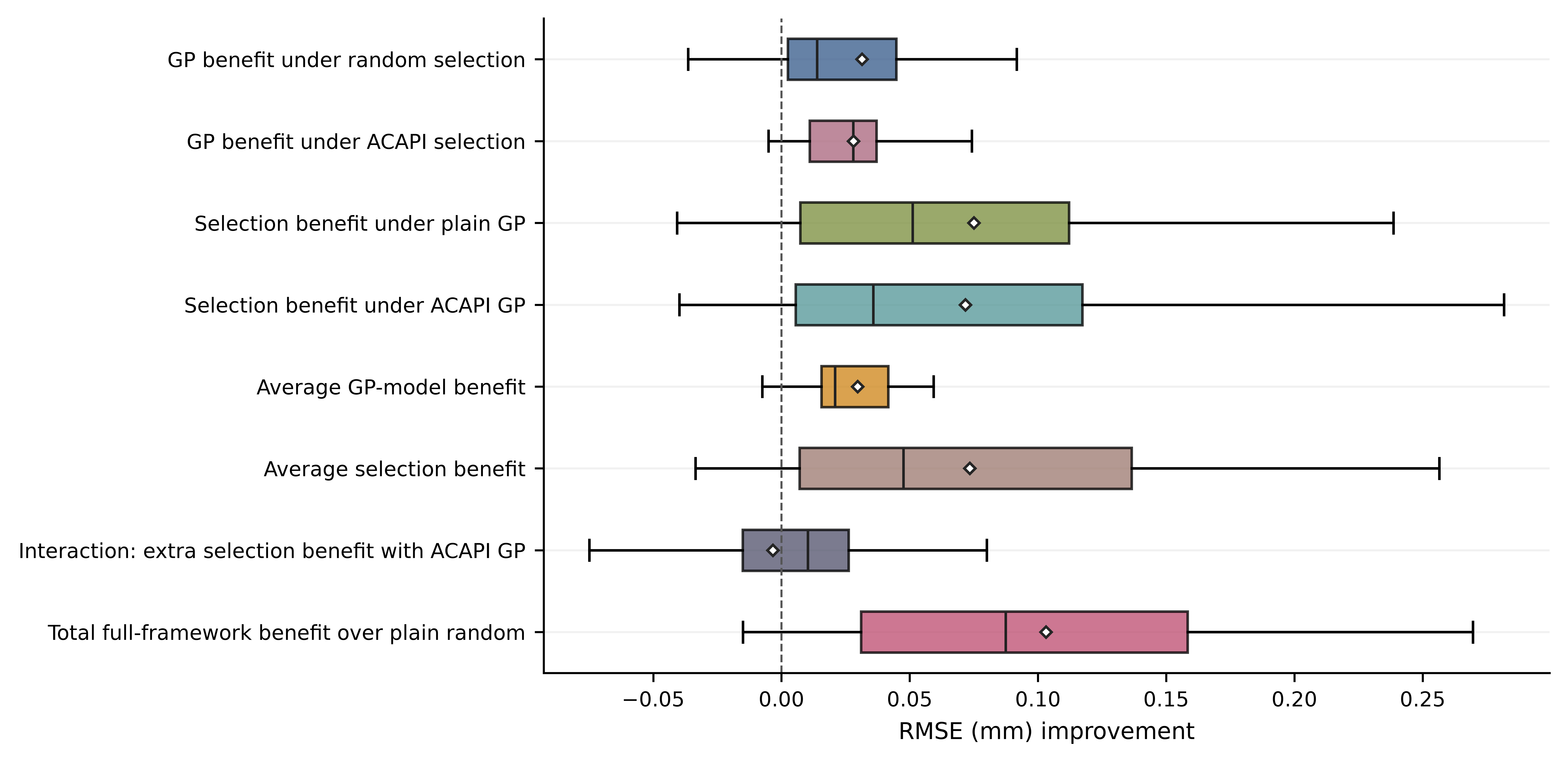}
  \caption{Run-paired RMSE contrasts from the component study. Positive values indicate an RMSE reduction for the named change. The interaction is the selection benefit with the process-informed GP minus the selection benefit with the baseline Mat\'ern GP. Each box summarizes the differences across 30 matched runs. Lines mark medians, diamonds mark means, and the dashed line indicates zero difference.}
  \label{fig:acapi-results-component-contrasts}
\end{figure}

Figure~\ref{fig:acapi-results-component-contrasts} shows that the mean interaction, \(-0.003\,\mathrm{mm}\), was small relative to its standard deviation of \(0.070\,\mathrm{mm}\) across runs. The two components therefore combined approximately additively, reducing mean RMSE by \(0.103\,\mathrm{mm}\) relative to the baseline GP with random selection. With the baseline Mat\'ern kernel, the coverage-aware rule achieved a mean RMSE of \(0.216\,\mathrm{mm}\), close to those of IVR, LCMD, and MV, each \(0.213\,\mathrm{mm}\) after rounding (Table~\ref{tab:acapi-results-matched-budget}). Using the process-informed covariance within the coverage-aware workflow reduced mean RMSE to \(0.188\,\mathrm{mm}\). In ACAPI-GP, this covariance defines both the distances used to assess coverage and the posterior covariances used to rank candidates.

\subsection{Transfer of ACAPI-GP-selected observations to other regressors}
\label{subsec:acapi-results-selection-transfer}

To test whether the selected observations retain their value for other model families, each of the eleven fixed-subset regressors was refitted in every run on two training sets. Both contained the same 15 initial observations and differed only in the 50 additions, which were either the original random additions or those selected by ACAPI-GP. The two fits used the same specification, tuning protocol, and seed, giving 330 matched pairs evaluated on the same held-out observations. The random-arm refits reproduced the original benchmark metrics to numerical precision.

\begin{table}[!ht]
  \centering
  \small
  \setlength{\tabcolsep}{4pt}
  \renewcommand{\arraystretch}{1.12}
  \caption{Effect of transferring ACAPI-GP-selected observations to other regressors on all held-out rows. RMSE reduction is relative to the mean RMSE with random additions. Wins count runs with lower RMSE under ACAPI-GP selection. MAE gain is mean MAE with random additions minus mean MAE with ACAPI-GP additions. Reductions and gains are calculated before rounding.}
  \label{tab:acapi-results-transfer}
  \begin{tabular}{@{}lrrrrr@{}}
    \hline
    & \multicolumn{2}{c}{Mean RMSE (mm)} & RMSE & RMSE & MAE gain \\
    Regressor & Random & ACAPI-selected & reduction (\%) & wins / 30 & (mm) \\
    \hline
    Decision Tree     & 0.356 & 0.290 & 18.4 & 20 & \(+0.038\) \\
    DNN               & 0.369 & 0.319 & 13.7 & 22 & \(+0.026\) \\
    Extra Trees       & 0.326 & 0.284 & 13.0 & 23 & \(+0.016\) \\
    Gradient Boosting & 0.312 & 0.289 &  7.4 & 21 & \(+0.013\) \\
    Lasso             & 0.402 & 0.385 &  4.3 & 19 & \(-0.016\) \\
    Linear Regression & 0.387 & 0.369 &  4.6 & 17 & \(-0.008\) \\
    MLP               & 0.348 & 0.260 & 25.4 & 26 & \(+0.039\) \\
    Random Forest     & 0.304 & 0.245 & 19.4 & 25 & \(+0.029\) \\
    RBF-SVR           & 0.314 & 0.300 &  4.4 & 18 & \(+0.012\) \\
    Ridge             & 0.393 & 0.375 &  4.5 & 16 & \(-0.008\) \\
    XGBoost           & 0.289 & 0.242 & 16.1 & 24 & \(+0.027\) \\
    \hline
  \end{tabular}
\end{table}

Mean RMSE decreased for all eleven regressors with the ACAPI-GP additions, by 4.3\% to 25.4\% (Table~\ref{tab:acapi-results-transfer}). The largest gains were for the MLP, random forest, and decision tree, and the most consistent gains, in at least 24 of 30 runs, were for the MLP, random forest, and XGBoost. XGBoost achieved the lowest mean RMSE among the transfer regressors, \(0.242\,\mathrm{mm}\), which remained higher than the \(0.188\,\mathrm{mm}\) of the full ACAPI-GP workflow on the same held-out sets. The selected observations therefore improve prediction across model families, while the choice of predictor still matters once those observations have been acquired.

\begin{figure}[!ht]
  \centering
  \includegraphics[width=\linewidth]{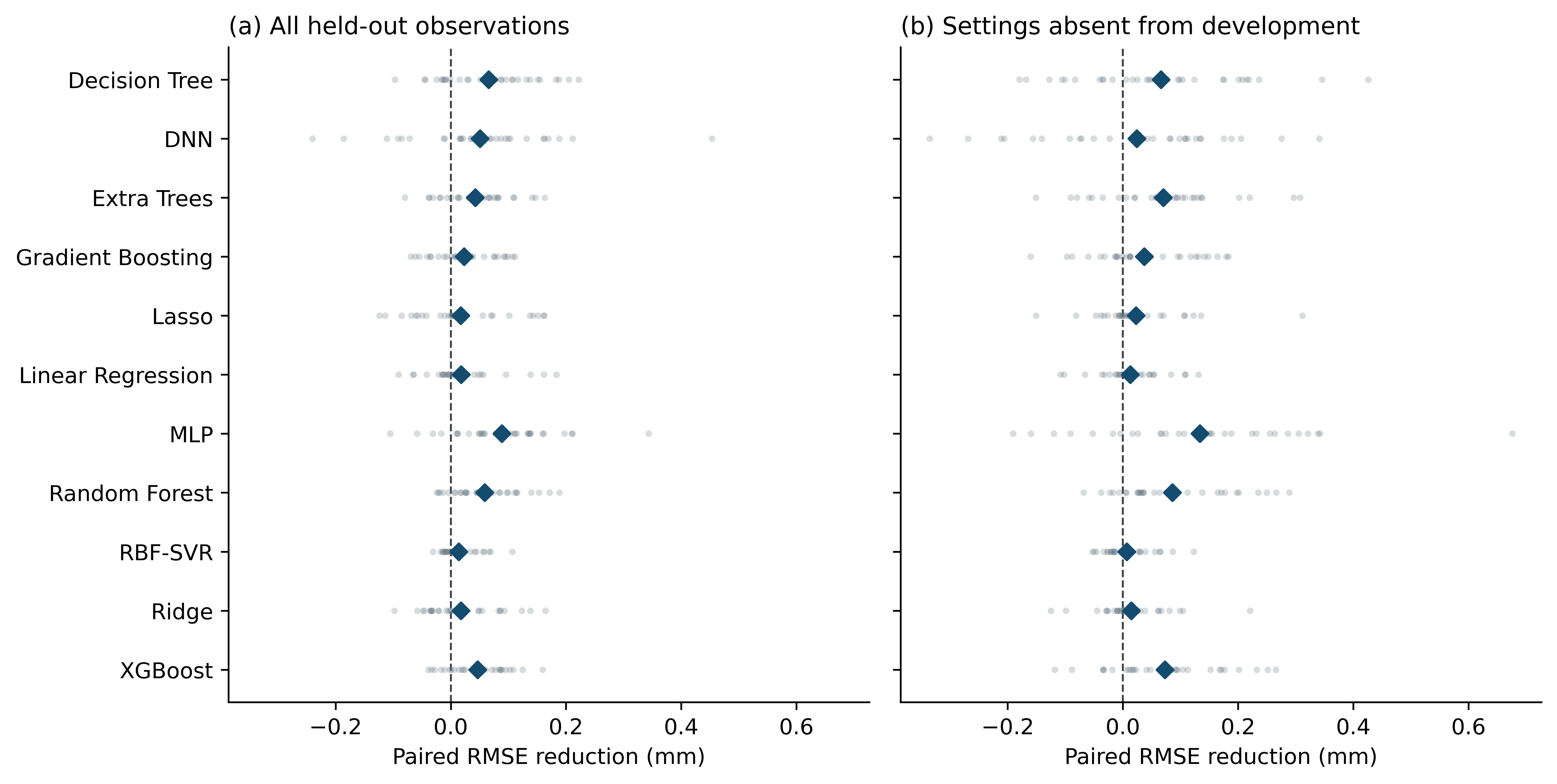}
  \caption{Paired RMSE reductions after transferring the ACAPI-GP additions to other regressors. (a) All held-out observations. (b) Held-out observations at exact printing settings absent from the development partition of the corresponding run. Each point is the random-arm RMSE minus the ACAPI-GP-selection RMSE for a matched run. Diamonds mark the mean paired differences, and the dashed line indicates zero change.}
  \label{fig:acapi-results-selection-transfer}
\end{figure}

Figure~\ref{fig:acapi-results-selection-transfer}(a) shows that the consistency of these gains varied by regressor. Mean \(R^2\) increased for all eleven regressors, whereas mean MAE improved for eight. For linear regression, ridge, and lasso, the selected observations lowered mean RMSE but raised mean MAE, and lower RMSE was obtained in only 16 to 19 of the 30 runs.

Figure~\ref{fig:acapi-results-selection-transfer}(b) restricts the comparison to held-out observations whose exact combination of five inputs was absent from the development partition, which gave 10 to 23 observations per run. Mean RMSE still decreased for all eleven regressors in this subset, for example from \(0.376\) to \(0.303\,\mathrm{mm}\) for XGBoost, although gains were less consistent for some models, such as RBF-SVR, which improved in 13 of 30 runs. The transfer gains therefore extend to settings that were absent from the development data within the same experimental dataset.

\subsection{Process-space coverage and regional prediction accuracy}
\label{subsec:acapi-results-process-coverage}

To locate the gain within the printing process, we examined the coverage of the final training sets, the errors at inputs with different levels of initial coverage, and the errors within individual process slices, using the seven sequential GP workflows at the main budget.

\begin{figure}[!ht]
  \centering
  \includegraphics[width=\linewidth]{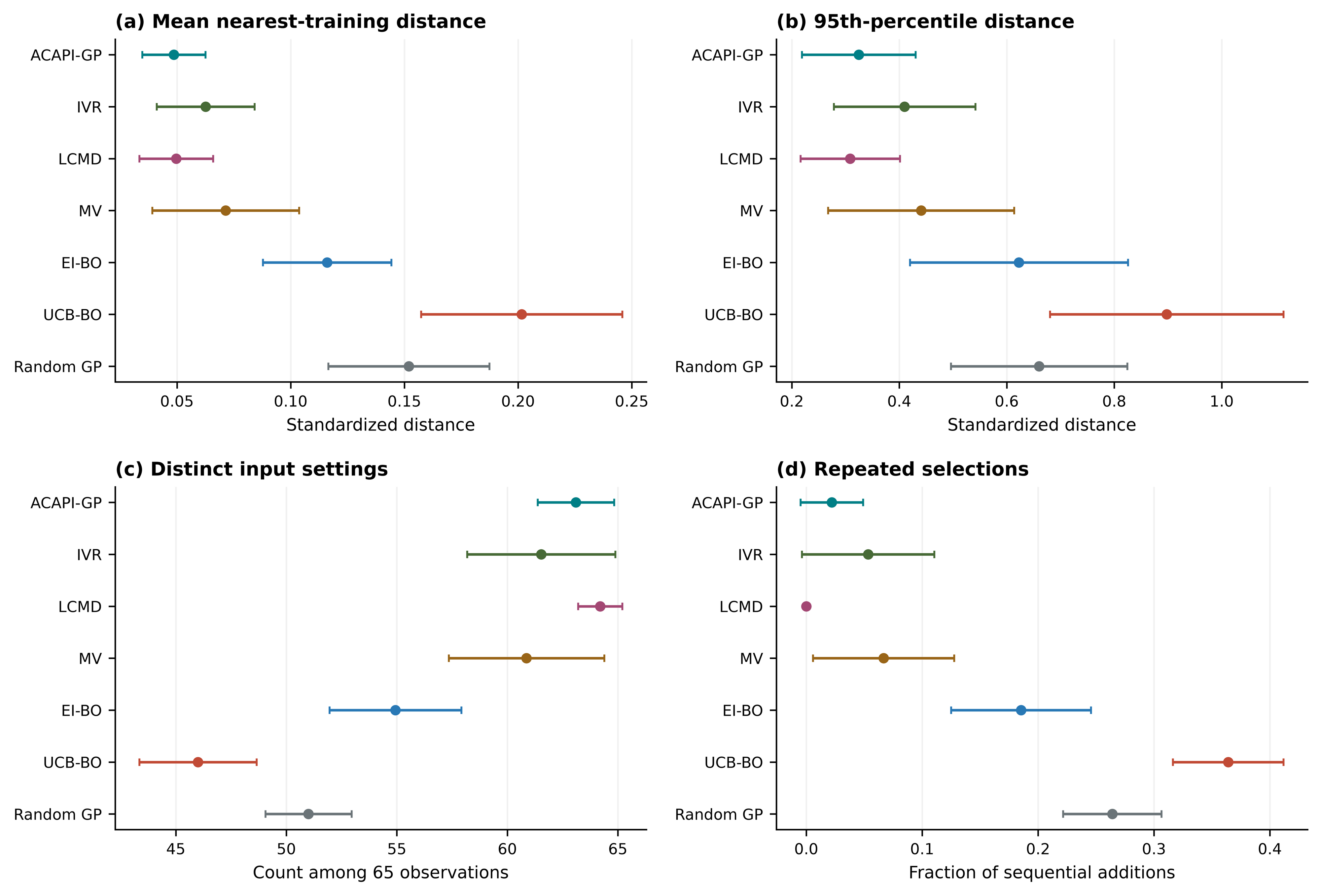}
  \caption{Process-space coverage after 50 sequential additions to the 15 initial observations. (a) Mean and (b) 95th percentile of the distances from each development input to its nearest training input in the common standardized input space. (c) Number of distinct five-input settings among the 65 acquired observations. (d) Fraction of sequential additions at a setting represented in the training set before acquisition. Points and error bars show means and standard deviations across the 30 matched runs.}
  \label{fig:acapi-results-final-coverage}
\end{figure}

For each development input, we computed the Euclidean distance to its nearest acquired input in the common standardized input space. ACAPI-GP achieved the lowest mean distance (\(0.049\)), closely followed by LCMD (\(0.050\)). Its mean 95th-percentile distance (\(0.325\)) was also close to the lowest value, obtained by LCMD (\(0.309\)) (Fig.~\ref{fig:acapi-results-final-coverage}(a,b)). At the same budget of 65 observations, ACAPI-GP covered 63.1 distinct settings on average, close to the 64.2 covered by LCMD and above the 51.0 covered by Random GP. ACAPI-GP revisited a previously acquired setting in only 2.2\% of sequential additions, compared with 26.4\% for Random GP (Fig.~\ref{fig:acapi-results-final-coverage}(c,d)). LCMD selected a new setting at every sequential step, consistent with its distance-based rule, under which an exact repeat has zero distance to an acquired input. ACAPI-GP therefore maintained broad coverage while choosing candidates within each prioritized region according to their expected reduction in predictive variance.

\begin{figure}[!ht]
  \centering
  \includegraphics[width=\linewidth]{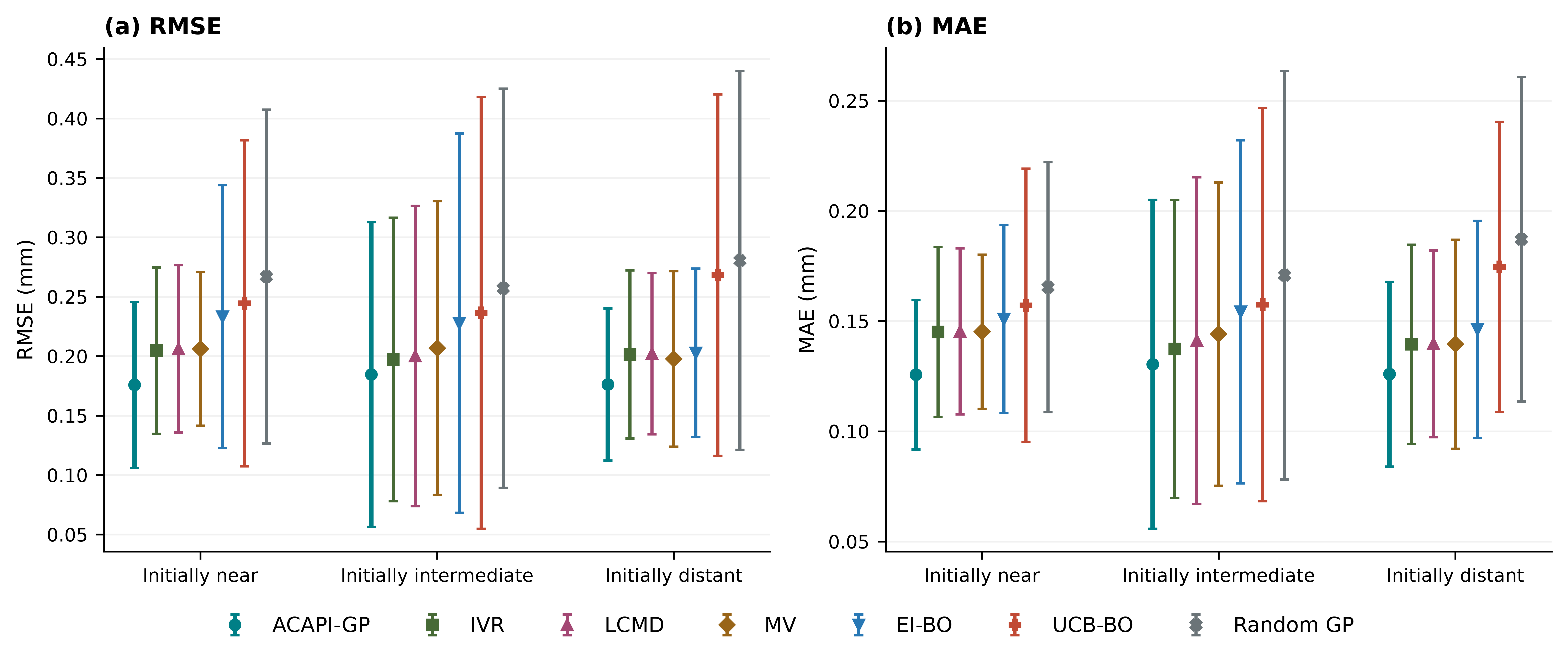}
  \caption{Held-out prediction accuracy by distance from the shared initial design. (a) RMSE. (b) MAE. Distance is the Euclidean distance to the nearest initial input in the common standardized space. The run-specific tercile cutoffs are calculated from the remaining development inputs and applied to the held-out inputs. Points and error bars show across-run means and standard deviations.}
  \label{fig:acapi-results-initial-distance}
\end{figure}

Held-out inputs were also grouped by their distance to the nearest initial observation, using run-specific tercile cutoffs from the remaining development inputs. ACAPI-GP had the lowest mean RMSE and MAE among the sequential workflows in all three groups (Fig.~\ref{fig:acapi-results-initial-distance}). In the initially distant group, mean RMSE was \(0.176\,\mathrm{mm}\) for ACAPI-GP, \(0.201\,\mathrm{mm}\) for IVR, \(0.202\,\mathrm{mm}\) for LCMD, and \(0.281\,\mathrm{mm}\) for Random GP. The prediction gains thus extended to conditions that were poorly represented in the starting design.

\begin{figure}[!ht]
  \centering
  \includegraphics[width=0.91\linewidth]{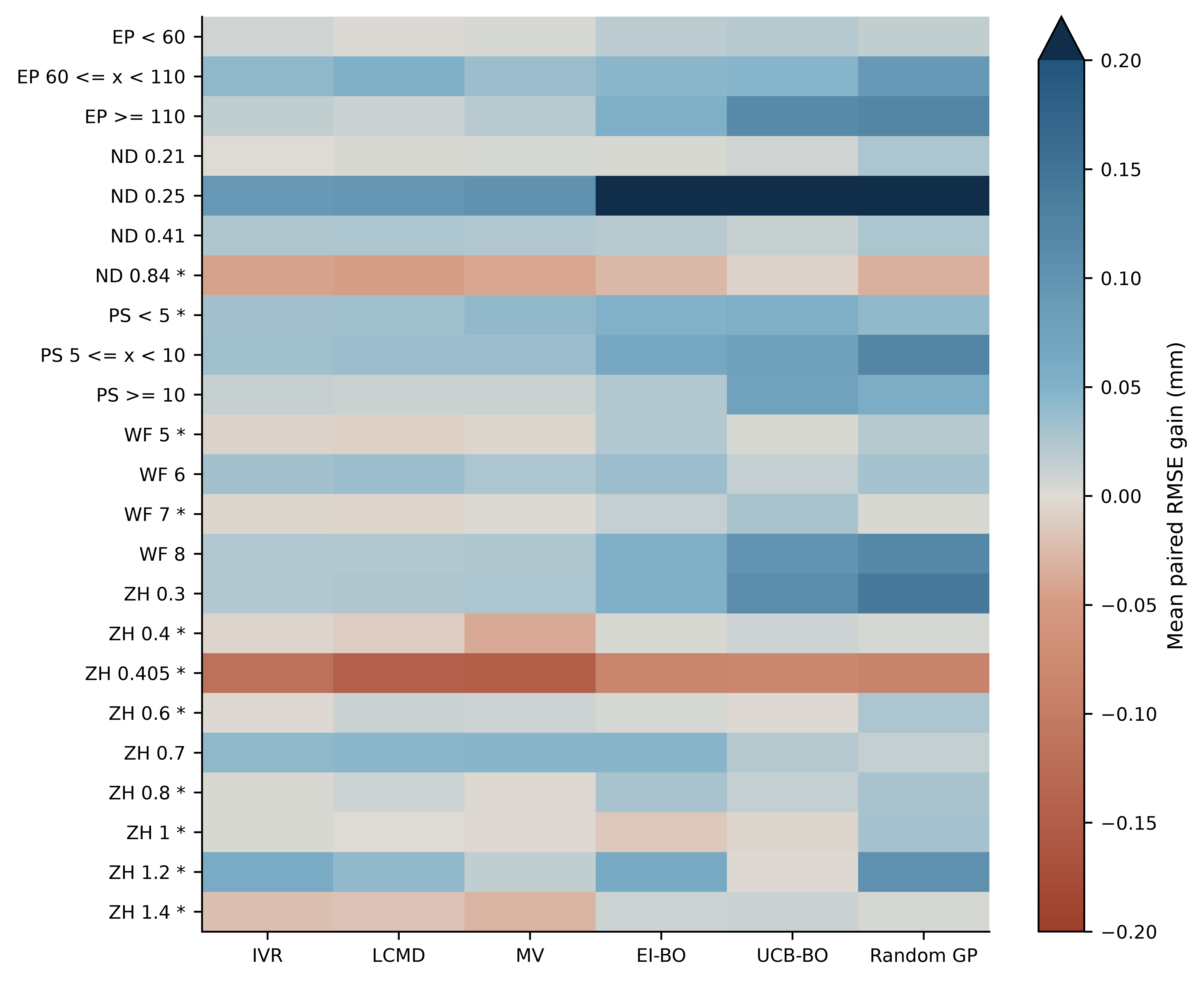}
  \caption{Mean paired regional RMSE gains of ACAPI-GP relative to the six sequential GP comparators. Each cell averages the comparator-minus-ACAPI-GP RMSE differences across runs with held-out observations in that slice. Positive values favor ACAPI-GP. The variables are extrusion pressure (EP, kPa), nozzle diameter (ND, mm), print speed (PS, mm/s), hydrogel concentration (WF, \% w/v), and standoff height (ZH, mm). Asterisks identify slices with fewer than ten source observations or fewer than five distinct settings. The upper colorbar extension indicates gains greater than \(0.20\,\mathrm{mm}\).}
  \label{fig:acapi-results-regional-gains}
\end{figure}

Finally, held-out observations were grouped by individual printing variables. Extrusion pressure and print speed were divided into bands at 60 and \(110\,\mathrm{kPa}\) and at 5 and \(10\,\mathrm{mm/s}\), and the remaining inputs were grouped at their recorded levels. ACAPI-GP achieved the lowest mean RMSE in 11 of the 12 process slices containing at least ten observations and at least five distinct settings in the full dataset (Fig.~\ref{fig:acapi-results-regional-gains}). The gains held against IVR and LCMD, the two strongest sequential comparators at the main budget. At a nozzle diameter of \(0.41\,\mathrm{mm}\), ACAPI-GP reduced mean RMSE by \(0.025\,\mathrm{mm}\) relative to IVR and \(0.027\,\mathrm{mm}\) relative to LCMD. At a standoff height of \(0.70\,\mathrm{mm}\), the corresponding reductions were \(0.042\) and \(0.044\,\mathrm{mm}\). In the remaining well-supported slice, at a nozzle diameter of \(0.21\,\mathrm{mm}\), ACAPI-GP closely matched IVR, with a mean RMSE difference of \(0.0007\,\mathrm{mm}\) in IVR's favor. Both IVR and LCMD achieved lower mean RMSE in some sparsely represented slices, including the \(0.84\,\mathrm{mm}\) nozzle diameter, where two observations shared a single setting.

\subsection{Accuracy as the observation budget changes}
\label{subsec:acapi-results-budget-sensitivity}

Two sweeps examined how accuracy depends on the observation budget. The first varied the initial design from 4 to 20 observations with 50 sequential additions, and the second used 15 initial observations and evaluated the models after 40 to 60 additions. The sequential workflows reached each checkpoint along a single acquisition trajectory per run, and the fixed-subset regressors were refitted on nested subsets of a common random ordering.

\begin{figure}[!ht]
  \centering
  \includegraphics[width=\linewidth]{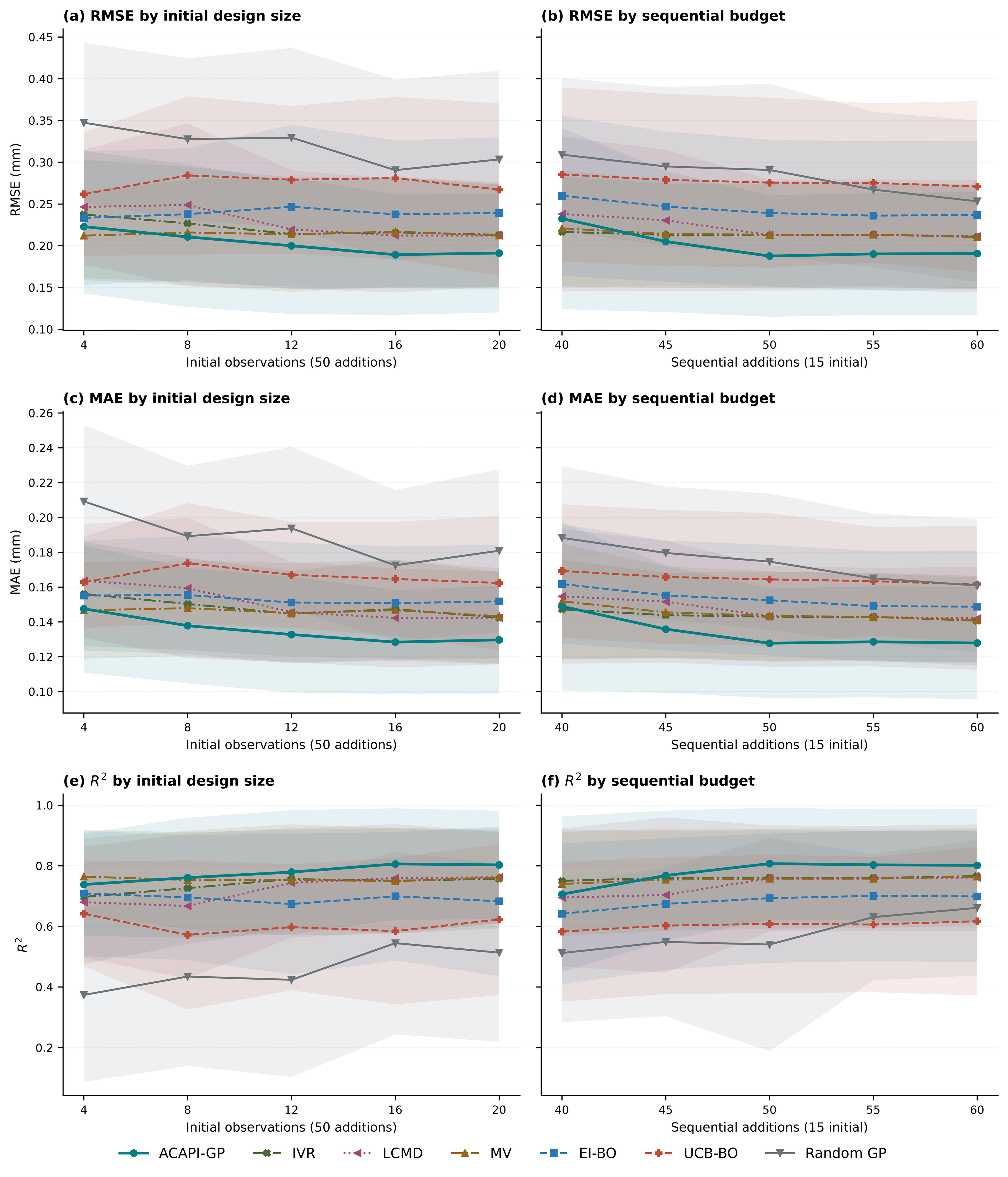}
  \caption{Held-out RMSE (a,b), MAE (c,d), and \(R^2\) (e,f) for the seven sequential GP workflows. Panels (a), (c), and (e) vary the number of initial observations while keeping 50 sequential additions fixed. Panels (b), (d), and (f) vary the number of sequential additions while keeping 15 initial observations fixed. Markers show means across 30 matched runs, and shaded bands span one standard deviation on either side of the mean. In the sequential-budget sweep, all checkpoints for a given method and run come from the same acquisition trajectory.}
  \label{fig:acapi-results-budget-sensitivity}
\end{figure}

With 50 additions, ACAPI-GP's mean RMSE decreased from \(0.223\,\mathrm{mm}\) with four initial observations to \(0.189\,\mathrm{mm}\) with 16 (Fig.~\ref{fig:acapi-results-budget-sensitivity}(a,c,e)). MV led on all three metrics at the smallest initial design, whereas ACAPI-GP led on all three from eight initial observations onward. Because a larger initial design also increased the final budget, these trends reflect both quantities.

With 15 initial observations, ACAPI-GP achieved the lowest mean RMSE and MAE and the highest mean \(R^2\) at every tested checkpoint from 45 additions onward (Fig.~\ref{fig:acapi-results-budget-sensitivity}(b,d,f)). IVR led on all three metrics at the earliest checkpoint, with a mean RMSE of \(0.217\,\mathrm{mm}\) after 40 additions. Over the next ten additions, ACAPI-GP reduced its mean RMSE from \(0.233\) to \(0.188\,\mathrm{mm}\), a decrease of about 19\%, and its mean RMSE changed little beyond 50 additions. By 45 additions, ACAPI-GP already achieved a mean RMSE of \(0.205\,\mathrm{mm}\) with 60 total observations, below the \(0.213\,\mathrm{mm}\) achieved by IVR with 65 observations.

At every tested observation budget, ACAPI-GP reduced mean RMSE by 24.6\% to 35.0\% relative to the best of the three fixed-subset regressors in Table~\ref{tab:acapi-results-budget-regressors}. Among the sequential workflows, it achieved the lowest mean RMSE and MAE and the highest mean \(R^2\) in eight of the ten tested configurations. The exceptions occurred at the smallest budget in each sweep, where MV led with four initial observations and 50 additions, and IVR led with 15 initial observations and 40 additions. Even at these two budgets, ACAPI-GP reduced mean RMSE by 28.1\% and 24.6\%, respectively, relative to the best fixed-subset regressor at the same budget.

\begin{table}[!ht]
  \centering
  \footnotesize
  \setlength{\tabcolsep}{3pt}
  \renewcommand{\arraystretch}{1.12}
  \caption{Held-out RMSE across the initial-size and sequential-budget sweeps. Values are means \(\pm\) standard deviations in millimeters across 30 matched runs. The three fixed-subset regressors were selected by mean RMSE at the 65-observation benchmark. For each configuration, the percentage reduction compares ACAPI-GP with the lowest mean RMSE among the three regressors and is calculated before rounding.}
  \label{tab:acapi-results-budget-regressors}
  \begin{tabular}{@{}rrrrrrrr@{}}
    \hline
    Initial & Added & Total & ACAPI-GP & XGBoost
      & \shortstack[r]{Random\\Forest}
      & \shortstack[r]{Gradient\\Boosting}
      & \shortstack[r]{RMSE\\reduction (\%)} \\
    \hline
    \multicolumn{8}{@{}l}{\emph{Varying the initial size}} \\
     4 & 50 & 54 & \(0.223\pm0.080\) & \(0.311\pm0.057\)
                 & \(0.310\pm0.070\) & \(0.324\pm0.064\) & 28.1 \\
     8 & 50 & 58 & \(0.211\pm0.084\) & \(0.301\pm0.072\)
                 & \(0.300\pm0.081\) & \(0.319\pm0.071\) & 29.9 \\
    12 & 50 & 62 & \(0.200\pm0.082\) & \(0.299\pm0.062\)
                 & \(0.317\pm0.077\) & \(0.314\pm0.066\) & 33.1 \\
    16 & 50 & 66 & \(0.189\pm0.072\) & \(0.291\pm0.073\)
                 & \(0.299\pm0.083\) & \(0.310\pm0.070\) & 35.0 \\
    20 & 50 & 70 & \(0.191\pm0.071\) & \(0.287\pm0.056\)
                 & \(0.300\pm0.077\) & \(0.298\pm0.059\) & 33.3 \\
    \hline
    \multicolumn{8}{@{}l}{\emph{Varying the number of additions}} \\
    15 & 40 & 55 & \(0.233\pm0.108\) & \(0.308\pm0.070\)
                 & \(0.311\pm0.086\) & \(0.319\pm0.074\) & 24.6 \\
    15 & 45 & 60 & \(0.205\pm0.084\) & \(0.300\pm0.068\)
                 & \(0.306\pm0.087\) & \(0.317\pm0.079\) & 31.7 \\
    15 & 50 & 65 & \(0.188\pm0.073\) & \(0.289\pm0.062\)
                 & \(0.304\pm0.086\) & \(0.312\pm0.075\) & 35.0 \\
    15 & 55 & 70 & \(0.190\pm0.073\) & \(0.282\pm0.067\)
                 & \(0.297\pm0.087\) & \(0.312\pm0.074\) & 32.6 \\
    15 & 60 & 75 & \(0.191\pm0.074\) & \(0.281\pm0.065\)
                 & \(0.290\pm0.086\) & \(0.306\pm0.073\) & 32.3 \\
    \hline
  \end{tabular}
\end{table}

\subsection{Computational cost and observation-time scenarios}
\label{subsec:acapi-results-computational-cost}

We recorded the wall-clock computation for each sequential GP workflow over a full trajectory of 15 initial observations and 50 additions. The timed operations were initial fitting, candidate selection, successive GP refits, and final evaluation. Common split preparation and file input and output were excluded. Three technical repeats were averaged within each of the 30 runs before summarizing variation across splits.

\begin{figure}[!ht]
  \centering
  \includegraphics[width=\linewidth]{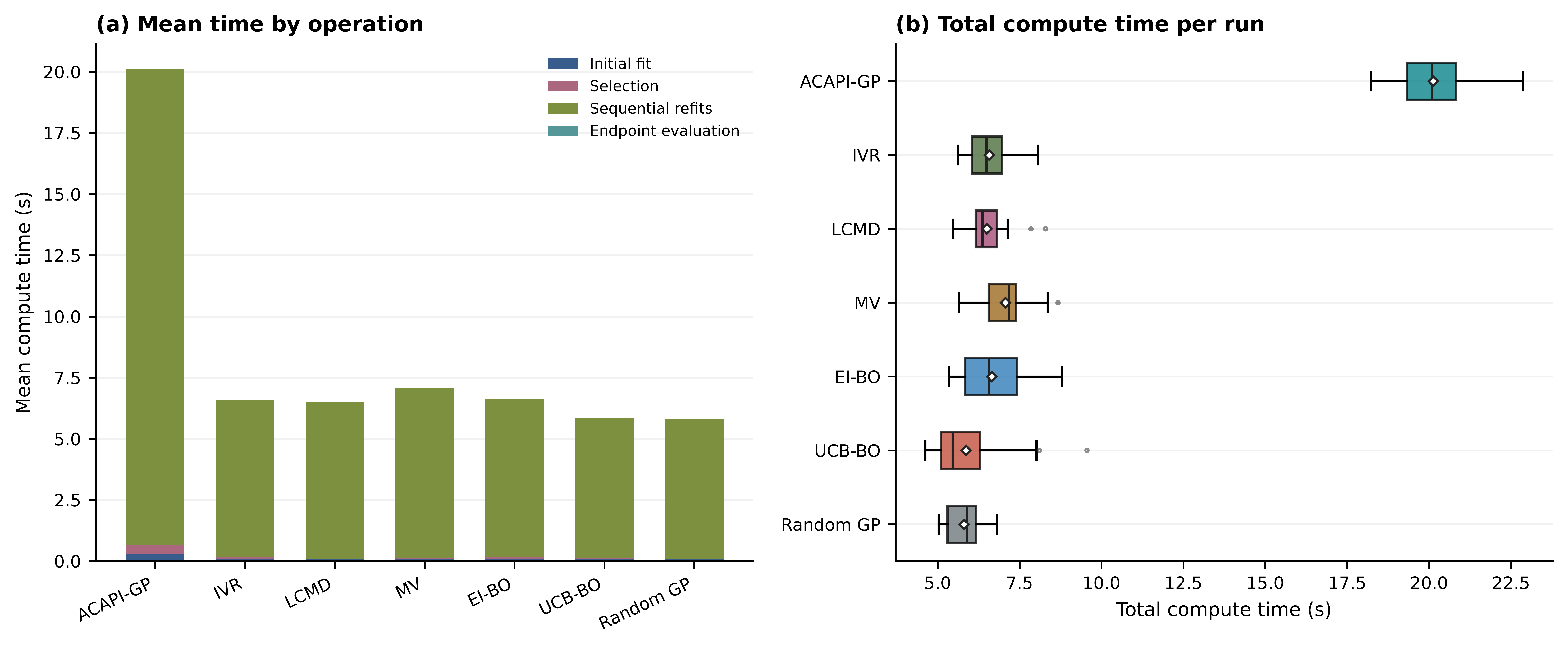}
  \caption{Measured computation time for the seven sequential GP workflows at 65 observations. (a) Mean time spent on initial fitting, acquisition decisions, sequential refits, and final evaluation. (b) Distribution of total compute time across the 30 runs. Technical repeats were averaged within each run. Box edges show quartiles, lines show medians, and diamonds show means.}
  \label{fig:acapi-results-computational-cost}
\end{figure}

ACAPI-GP took \(20.12\pm1.17\,\mathrm{s}\) per trajectory, compared with \(6.57\pm0.62\,\mathrm{s}\) for IVR, \(6.50\pm0.61\,\mathrm{s}\) for LCMD, and \(7.07\pm0.68\,\mathrm{s}\) for MV (Fig.~\ref{fig:acapi-results-computational-cost}(b)). Sequential refits accounted for \(19.45\,\mathrm{s}\), or about 97\% of the mean ACAPI-GP total. Candidate selection across the 50 additions took \(0.37\,\mathrm{s}\) on average. The operation breakdown in Fig.~\ref{fig:acapi-results-computational-cost}(a) shows that GP refitting accounted for most of the additional computation.

To place this overhead in context, Table~\ref{tab:acapi-results-observation-time} adds an assumed collection time for each of the 65 observations, under serial collection with no separate setup time. At one minute per observation, computation accounted for 0.51\% of ACAPI-GP's serial time and 0.18\% of MV's, and these shares fall further as the time per observation increases. The \(13.05\,\mathrm{s}\) difference between the two workflows is therefore negligible relative to the time required to print and measure filaments.

\begin{table}[!ht]
  \centering
  \small
  \setlength{\tabcolsep}{5pt}
  \renewcommand{\arraystretch}{1.12}
  \caption{Estimated serial time for ACAPI-GP and MV at a budget of 65 observations. Total time adds measured computation to 65 times the assumed collection time per observation. Computation shares are means of the run-level percentages. The zero-duration row gives the computational reference.}
  \label{tab:acapi-results-observation-time}
  \begin{tabular}{@{}rrrrr@{}}
    \hline
    & \multicolumn{2}{c}{ACAPI-GP} & \multicolumn{2}{c}{MV} \\
    \shortstack{Assumed time per\\observation (min)}
      & \shortstack{Serial time\\(min)}
      & \shortstack{Compute share\\(\%)}
      & \shortstack{Serial time\\(min)}
      & \shortstack{Compute share\\(\%)} \\
    \hline
     0 &    0.34 & 100.000 &    0.12 & 100.000 \\
     1 &   65.34 &   0.513 &   65.12 &   0.181 \\
     5 &  325.34 &   0.103 &  325.12 &   0.036 \\
    15 &  975.34 &   0.034 &  975.12 &   0.012 \\
    60 & 3900.34 &   0.009 & 3900.12 &   0.003 \\
    \hline
  \end{tabular}
\end{table}

\subsection{Role of the process-informed covariance}
\label{subsec:acapi-results-key-findings}

The results indicate how the process-informed covariance supports both prediction and acquisition. Its additive terms link printing settings through material delivery, deposition geometry, and hydrogel composition, so that a small number of acquired widths can inform predictions at related settings, while the Mat\'ern term captures the remaining nonlinear variation. The penalized fit allows the group amplitudes to adapt to the acquired data. For example, the median pressure--speed amplitude across runs increased from 0.104 after the initial fit to 0.464 at the final budget. In acquisition, the same covariance determines which process differences contribute to a region's coverage deficit and how much each candidate is expected to reduce predictive variance elsewhere. This shared role helps explain why the coverage-aware rule gained an advantage over MV, IVR, and LCMD when paired with the process-informed covariance, and why observations selected to extend coverage also improved predictions at related settings.

\section{Conclusion}
\label{sec:acapi-conclusion}

Accurate prediction of filament width is essential for controlling scaffold architecture in extrusion bioprinting, yet the experiments required to build such a predictor are costly. We developed ACAPI-GP, which couples a process-informed Gaussian process with a two-stage acquisition rule. The covariance links printing settings through descriptors of material delivery, deposition geometry, and hydrogel composition, and the same fitted covariance is used both to identify the least-represented region of the design space and to select, within that region, the setting expected to reduce predictive variance most. In a retrospective evaluation on alginate--carboxymethyl cellulose extrusion data, ACAPI-GP achieved the lowest mean RMSE among 18 methods at a budget of 65 observations. Its mean RMSE was 11.7\% lower than that of IVR and about 22\% lower than that of the best regressor trained on the same ACAPI-GP-selected observations.

Several insights emerge from these results. First, coverage-aware acquisition accounted for the larger reduction in mean RMSE in the component study. The observations selected by ACAPI-GP also reduced mean RMSE for all eleven regressors in the transfer study, showing that the selected training sets were useful across model families. Second, ACAPI-GP achieved broad process-space coverage with few revisits. At a budget of 65 observations, it covered 63.1 distinct settings on average, close to LCMD's 64.2 and above the 51.0 obtained by Random GP. Third, the process-informed covariance provided a further gain. With the standard Mat\'ern kernel, coverage-aware acquisition performed similarly to IVR, LCMD, and MV. With the process-informed covariance, the workflow achieved the lowest mean RMSE. The fitted covariance shapes both the distances used to identify gaps in coverage and the expected predictive benefit of observing a candidate within those regions. Finally, the advantage varied across the tested budgets. MV led with four initial observations and 50 additions, and IVR led with 15 initial observations and 40 additions. ACAPI-GP led in the other eight budget configurations.

These conclusions are subject to several limitations. The evaluation was retrospective and drew observations from a finite pool collected in a single printing campaign with one hydrogel family and one printer. Because the data were split by row, some held-out observations shared printing settings with training observations, so the results primarily measure prediction within the represented process space. The process descriptors were derived for pneumatic extrusion of shear-thinning hydrogels and may require revision for other inks or extrusion mechanisms. The additional computation, about 13 to 14 seconds per acquisition sequence relative to MV, IVR, and LCMD, was negligible relative to the time required to print and measure a filament.

Future work should test ACAPI-GP prospectively, printing each selected setting and evaluating the resulting model on settings withheld from the campaign, to quantify the reduction in physical experiments needed to reach a target accuracy. Extending the framework to other inks, printers, and extrusion mechanisms would show whether the process-informed covariance transfers across materials. More broadly, the same approach applies wherever experiments are costly and the governing relations between inputs and response are partly known, including other bioprinting modalities and manufacturing processes. Further extensions include batch selection for printers that run several conditions in parallel, joint prediction of width and other fidelity measures such as porosity, and the use of the fitted model to identify settings that achieve a target filament width. Finally, conditioning a pretrained tabular foundation model on the acquired widths could help rank candidates within the region prioritized by ACAPI-GP when very few initial observations are available.

\section*{CRediT authorship contribution statement}

\textbf{Ahmed Shoyeb Raihan:}
Conceptualization, Methodology, Software, Validation, Formal analysis,
Investigation, Data curation, Visualization, Writing -- original draft. \textbf{MD Ahasan Habib:}
Investigation, Domain Knowledge, Resources, Writing -- review \& editing. \textbf{Shah M Limon:}
Investigation, Domain Knowledge, Resources, Writing -- review \& editing. \textbf{Imtiaz Ahmed:}
Conceptualization, Supervision, Investigation, Resources,
Project administration, Writing -- review \& editing.

\section*{Data and code availability}

The processed data and code supporting this study are available from the corresponding author upon reasonable request.

\section*{Declaration of competing interests}

The authors declare that they have no known competing financial interests or personal relationships that could have influenced the work reported in this article.

\section*{Declaration of generative AI and AI-assisted technologies in the manuscript preparation process}

During manuscript preparation, the authors used OpenAI Codex to assist with drafting and revising selected passages and to improve grammar, wording, and clarity.

\appendix
\section{Nomenclature}
\label{app:nomenclature}

\begingroup
\small
\setlength{\tabcolsep}{4pt}
\renewcommand{\arraystretch}{0.94}

\noindent
\begin{tabularx}{\linewidth}{@{}
  >{\raggedright\arraybackslash}p{0.13\linewidth}
  >{\raggedright\arraybackslash}X
  @{\hspace{0.8em}}
  >{\raggedright\arraybackslash}p{0.13\linewidth}
  >{\raggedright\arraybackslash}X@{}}
\hline
\textbf{Abbrev.} & \textbf{Meaning} &
\textbf{Abbrev.} & \textbf{Meaning} \\
\hline
ACAPI-GP & Adaptive Coverage-Aware Process-Informed Gaussian Process
  & LCMD & Largest-cluster maximum-distance selection \\
BO & Bayesian optimization
  & MAE & Mean absolute error \\
CMC & Carboxymethyl cellulose
  & ML & Machine learning \\
DNN & Deep neural network
  & MLP & Multilayer perceptron \\
EI, EI-BO & Expected improvement and BO using expected improvement
  & MV & Maximum variance \\
GP & Gaussian process
  & PBS & Phosphate-buffered saline \\
iid & Independent and identically distributed
  & RBF-SVR & Support vector regression with a radial basis function kernel \\
IVR & Integrated variance reduction
  & RMSE & Root mean square error \\
L-BFGS,\newline L-BFGS-B
  & Limited-memory Broyden--\allowbreak Fletcher--\allowbreak
    Goldfarb--\allowbreak Shanno and its bound-constrained variant
  & UCB,\newline UCB-BO
  & Upper confidence bound and BO using the upper confidence bound \\
w/v & Weight per volume
  & XGBoost & Extreme gradient boosting \\
\hline
\end{tabularx}

\par\medskip
\noindent
\begin{tabularx}{\linewidth}{@{}
  >{\raggedright\arraybackslash}p{0.29\linewidth}
  >{\raggedright\arraybackslash}X@{}}
\hline
\textbf{Code or symbol} & \textbf{Meaning} \\
\hline
EP (\(P_i\)), PS (\(V_i\)), ND (\(D_i\))
  & Extrusion pressure, print speed, and nozzle diameter, respectively \\
ZH (\(H_i\)), WF (\(W_i\))
  & Nozzle standoff height and hydrogel concentration, respectively \\
FW, \(y_i\) & Recorded filament width \\
\(\mathbf{x}_i,\mathbf{z}_i\)
  & Original and standardized input vectors for row \(i\) \\
\(\bar{y}_0,s_y\) & Mean and scale of the initial widths \\
\(\widetilde{y}_i,\widehat{y}_t(\mathbf{x})\)
  & Standardized observed width and fitted width predictor in the original units \\
\(t,n_0,n_t,B\)
  & Number of additions so far, initial sample size, current sample size,
    and sequential acquisition budget \\
\(\mathcal{I}_{\mathrm{dev}},\mathcal{I}_{\mathrm{test}}\)
  & Development and held-out test row index sets \\
\(\mathcal{A}_t,\mathcal{U}_t,\mathcal{E}_t\)
  & Acquired, remaining candidate, and eligible candidate row index sets \\
\(f,m_t,k_t\)
  & Latent width function, GP prior mean, and fitted signal kernel \\
\(\mathbf{K}_t,\mathbf{C}_t\)
  & Signal covariance matrix and covariance matrix used for fitting \\
\(\mu_t,c_t,\sigma_t,\sigma_t^2\)
  & GP posterior mean, covariance, latent standard deviation, and latent variance \\
\(\sigma_f^2,\ell_j,\sigma_{n,t}^2,\epsilon\)
  & Mat\'ern signal variance, input length scale, observation noise variance,
    and diagonal jitter \\
\(\mathbf{h},\mathbf{q}_g,\lambda_{g,t}\)
  & Process descriptor vector, scaled descriptors for group \(g\),
    and covariance amplitude for group \(g\) \\
\(d_t^2,j_t(i),\mathcal{C}_{t,j},S_{t,j}\)
  & Squared kernel distance, index of the nearest acquired row,
    candidate cluster, and aggregate coverage deficit \\
\(\Delta v_t(r;i),G_t(i),i_t^\star\)
  & Variance reduction at reference row \(r\) from observing candidate \(i\),
    average reduction over the development rows, and selected row \\
\(\xi,\kappa\) & EI improvement margin and UCB uncertainty weight \\
\(\tau_h,\tau_d\) & Descriptor-scale floor and squared-distance tolerance \\
\(N_{\mathrm{test}},e_i,R^2\)
  & Number of held-out rows, prediction error for test row \(i\),
    and coefficient of determination \\
\hline
\end{tabularx}
\par
\endgroup

\bibliographystyle{elsarticle-num} 
\bibliography{references}






\end{document}